\documentclass[10pt,twocolumn,letterpaper]{article}
\usepackage[letterpaper,left=0.75in,right=0.75in,top=0.72in,bottom=0.78in,columnsep=0.28in]{geometry}
\usepackage{times}
\usepackage[T1]{fontenc}
\usepackage[utf8]{inputenc}
\usepackage{microtype}
\usepackage{url}
\usepackage[authoryear,square,semicolon]{natbib}
\let\cite\citep

\usepackage[table]{xcolor}
\definecolor{FGSBlue}{HTML}{1565A6}
\usepackage[hidelinks]{hyperref}
\usepackage[small,labelfont=bf]{caption}
\usepackage{graphicx}
\usepackage{amsmath,amssymb,amsthm}
\usepackage{booktabs,array,tabularx,multirow}
\usepackage{algorithm}
\usepackage{algorithmic}
\usepackage{enumitem}
\usepackage{titlesec}
\usepackage{placeins}
\setlist[itemize]{leftmargin=*,itemsep=2pt,topsep=4pt}
\titleformat{\section}{\large\bfseries}{\thesection}{0.6em}{}
\titleformat{\subsection}{\normalsize\bfseries}{\thesubsection}{0.5em}{}
\titlespacing*{\section}{0pt}{10pt plus 2pt minus 1pt}{5pt plus 1pt}
\titlespacing*{\subsection}{0pt}{7pt plus 1pt}{3pt plus 1pt}
\titlespacing*{\paragraph}{0pt}{6pt plus 1pt minus 1pt}{0.6em}
\newtheorem{theorem}{Theorem}
\newtheorem{proposition}{Proposition}
\newcommand{\FGS}{\textsc{FGS}}
\newcommand{\E}{\mathbb{E}}
\newcommand{\Prob}{\mathbb{P}}
\newcommand{\RN}{\operatorname{RN}_{32}}
\newcommand{\src}{\mathrm{src}}
\newcommand{\ind}{\mathbf{1}}
\DeclareMathOperator*{\argmax}{arg\,max}
\DeclareMathOperator*{\argmin}{arg\,min}
\makeatletter
\def\@maketitle{\newpage\null\vskip 0.25em%
\begin{center}%
{\Large\bfseries\@title\par}%
\vskip 0.85em%
{\large\@author\par}%
\vskip 0.4em%
{\normalsize College of Computing and Data Science\\
Nanyang Technological University, Singapore\par}%
\vskip 0.3em%
{\small\href{mailto:pw.xing@ntu.edu.sg}{\texttt{pw.xing@ntu.edu.sg}}\par}%
\end{center}\vskip 0.8em}
\makeatother
\hypersetup{pdftitle={Filtered Gumbel Sampling: Accelerating Reproducible Token Selection in Large Language Models},pdfauthor={Pengwei Xing},pdfsubject={Reproducible token selection and GPU sampling},pdfkeywords={large language models, Gumbel sampling, GPU, reproducibility}}
\title{Filtered Gumbel Sampling: Accelerating Reproducible\\Token Selection in Large Language Models}
\author{Pengwei Xing}
\begin{document}
\maketitle
\begin{abstract}
Replaying a language model can require the exact token it chose on each random draw. Standard Gumbel-Max sampling evaluates two nested logarithms for every token to select just one.

We introduce Filtered Gumbel Sampling (FGS). One fast logarithm gives an upper bound on each candidate's score. Once a candidate's full score exceeds all remaining bounds, the winner is known. A graphics processing unit (GPU) searches small groups of tokens in parallel. If a short search cannot identify a winner, the GPU evaluates the entire group.

We analyze the unrestricted search in real arithmetic with independent continuous uniform draws. For arbitrary model scores, we prove that each group with at least one eligible token requires fewer than 1.297 full evaluations in expectation. We separately check the bounds in floating-point arithmetic.

On an NVIDIA H100 at batch size 128, FGS speeds up the Gumbel Substitution sampler by $1.51\times$ and the vLLM sampling routine by $1.17\times$. It reproduces the token and every bit of the winning score in all 16,384 Gumbel Substitution decisions per device and matches all 5,120 vLLM tokens tested. At batch size one, the original vLLM routine is slightly faster.

\end{abstract}

\section{Introduction}
\label{sec:intro}
Sampling different sequences lets a language model explore several solutions to a problem \cite{alphacode2023,deepseek2025}. Some applications also need to recover a particular choice. In speculative decoding, a small model proposes tokens to a larger one. Changing the proposal model may need to leave the larger model's choices unchanged \cite{daliri2025,zeng2026}. A verifier checking a generation may also need the score that won a particular draw \cite{karvonen2025}.

\paragraph{Why preserve a particular draw?}
Consider Gumbel Substitution (GS) in reinforcement learning \cite{fanucci2026}. A sampler and a trainer each compute a score for every possible next token. They add the same random noise to their respective scores, called \emph{logits}, and each selects its own winner.

Small differences in logits can change the winner. The final matrix multiplication that produces logits is called the \emph{output projection}. Changing its precision changed 85 of 8,192 choices in our replay experiment (Section~\ref{sec:precision-cost}). A faster sampler must preserve those disagreements too.

We call the existing program the \emph{reference sampler}. Matching its distribution over many draws leaves individual choices unconstrained. We study how to speed up the program while preserving its output on each draw, a problem we call \emph{reference-preserving acceleration}.

\begin{figure*}[t]
\centering
\includegraphics[width=.91\textwidth]{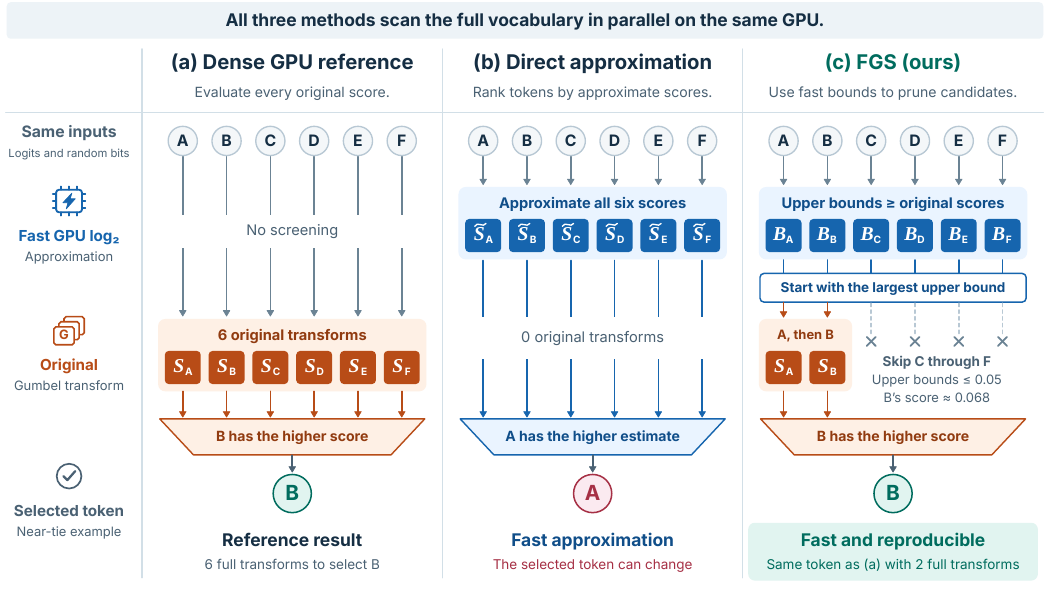}
\caption{\textbf{A fast logarithm can safely eliminate a candidate even when it cannot rank two close scores.}
In a constructed two-token test, the reference score of B exceeds that of A by $9.69\times10^{-8}$. Direct approximation reverses the gap to $-7.45\times10^{-8}$. FGS checks A and B with the reference arithmetic and returns B. The four additional tokens illustrate how bounds below the best score rule out further work.}
\label{fig:overview}
\end{figure*}
\begin{table*}[t]
\centering\small
\caption{\textbf{Where does the sampling work go?} Methods starting from hidden states must also compute logits. Those given the noise can skip generating it. We time sampling from logits, including random number generation.}
\label{tab:scope}
\setlength{\tabcolsep}{3.2pt}
\renewcommand{\arraystretch}{1.12}
\begin{tabularx}{\linewidth}{@{}l l >{\raggedright\arraybackslash}X l@{}}
\toprule
Method & Starting point & Treatment of candidates & Comparison here\\
\midrule
GS \cite{fanucci2026} & Logits, public keys & Compute each score with fixed arithmetic & Token and score bits\\
vLLM \cite{vllm2026} & Logits, seed, position & Assign a draw and score to each token & Token on each draw\\
FlashInfer \cite{flashinfer2026} & Logits, Philox draws & Generate noise and find the maximum & Transfer (App.~\ref{app:transfer})\\
FlashSampling, Alg.~I.1 \cite{ruiz2026} & Logits, random state & Stream all perturbed scores & Algorithm only\\
FlashSampling, fused \cite{ruiz2026} & Hidden states, weights & Sample while computing the logits & Algorithm only\\
SonicSampler \cite{sonic2026} & Logits, pre-drawn noise & Truncate, perturb and select & Algorithm only\\
\midrule
\rowcolor{FGSBlue!7}\textbf{FGS (ours)} & Logits, original keys & Bound all scores and check contenders & Reference outputs\\
\bottomrule
\end{tabularx}
\end{table*}

\paragraph{Where does the cost arise?}
Gumbel-Max \cite{huijben2023} turns a uniform random number into noise by applying two nested logarithms. GPU routines such as the one in vLLM do this in parallel \cite{rialland2026,vllm2026}. Each choice still requires 151,936 transformations in the Qwen2.5 models we study \cite{qwen2025}.

Fast approximations can reverse the order of two close scores (Figure~\ref{fig:overview}). \citet[Appendix~J]{ruiz2026} also report a failed distributional test with fast arithmetic. Yet a token can be ruled out as soon as we know that it cannot reach a score already attained.

\emph{Can a fast logarithm tell us which scores we can safely skip?} Filtered Gumbel Sampling (FGS) uses one such logarithm to bound each score from above. It checks the token with the largest bound using the original computation. That token wins if its score exceeds all other bounds. Otherwise the search continues.

Each check depends on the previous one. To keep the GPU busy, FGS splits the vocabulary into groups called \emph{tiles} and searches them in parallel. When the search limit is reached and the winner is still uncertain, the GPU evaluates the entire tile.

\paragraph{Contributions.}
\begin{itemize}[topsep=2pt,itemsep=2pt]
\item We derive a one-logarithm bound and show how to account for rounding so that screening preserves the reference output.
\item We bound the expected number of full evaluations independently of tile width. In the ideal model, increasing the search limit gives an exponentially decreasing bound on the probability of exceeding it.
\item We implement FGS for GS and vLLM. On H100 at batch size 128, sampling latency falls by $33.9\%$ and $14.2\%$, respectively. FGS reproduces every tested choice, including all 85 disagreements in GS.
\end{itemize}

\newpage
\section{Related Work}
\label{sec:related}
\paragraph{Reusing a random draw.}
Sharing Gumbel noise links choices in counterfactual generation \cite{oberst2019,ravfogel2025} and speculative decoding \cite{daliri2025,zeng2026}. SamePath assigns noise by seed, position and token \cite{samepath2026}. Canonifier also specifies arithmetic order and precision \cite{canon2026}. GS lets a trainer reuse public noise \cite{fanucci2026}. We preserve its choice and score.

\paragraph{Reducing the work of sampling.}
A* Sampling \cite{maddison2014} prunes a search over random perturbations. LazyGumbels \cite{mussmann2017} draws the tail conditionally. FastGM \cite{qi2020} shares work across draws. Our basic bound orders tokens as in priority sampling \cite{duffield2007}. Similar priorities appear in approximate sampling \cite{shin2026}. We keep the original draws and use this order only to decide which scores to compute.

\paragraph{Sampling on GPUs.}
Table~\ref{tab:scope} compares where each method starts. FlashSampling can combine projection and sampling. Its standalone algorithm scores all tokens \cite[Algorithm~I.1]{ruiz2026}. SonicSampler receives precomputed noise \cite{sonic2026}. Our timings start from logits and include noise generation. Appendix~\ref{app:transfer} tests FGS with FlashInfer \cite{flashinfer2026}.

\paragraph{Screening before full evaluation.}
Adaptive arithmetic \cite{shewchuk1997} and early rejection \cite{ertl2020} defer costly work. Dashing~2 bounds logarithms to screen exponential draws \cite{baker2023dashing}. \citet{haney2022} narrow intervals for noisy maxima. FGS bounds a particular Gumbel computation and limits sequential work per tile.

\section{Preliminaries and Problem Definition}
\label{sec:prelim}
\subsection{Gumbel-Max sampling}
At each generation step, the model assigns a logit $z_i$ to each of $V$ tokens. Choosing the largest logit always gives the same token for these inputs. Gumbel-Max adds random noise before taking the maximum.

Draw $U_i$ independently and uniformly from $(0,1)$ for each token. The first transformation gives an exponential variable $E_i$ of unit rate. Its negative logarithm gives standard Gumbel noise, which we add to the logit to obtain the score
\begin{equation}
 E_i=-\log(1-U_i),\qquad s_i=z_i-\log E_i .
 \label{eq:ideal}
\end{equation}
The token with the largest score wins. Token $i$ wins with probability $e^{z_i}/\sum_j e^{z_j}$ \cite{maddison2014}. Small draws give large positive noise.

\subsection{What must replay preserve?}\label{sec:replay}
Swapping two independent uniform draws leaves each token's probability of winning unchanged. But the noise that made one token win may now go to the other. To replay a decision we need to know which draw went to each token.

Sometimes the winning score matters too. In GS, the sampler proposes a token and the trainer scores it using its own logits and the same noise. A verifier can compare the trainer's highest score with the score it assigns to the proposal \cite{fanucci2026}. Changing the highest score can change this gap even if the winning token stays the same.

\subsection{Problem definition}
Consider the Gumbel-Max routine in vLLM. Given the model's logits, it generates noise for each token, adds the noise to the logit and selects the token with the highest score. We call the existing implementation the \emph{reference sampler}.

To repeat that choice, we need the seed that initializes the random number generator. We also need the request information that determines which draw each token receives. We call these inputs the \emph{random state}.

The GPU stores each score in a finite number of bits. Two distinct scores can therefore round to the same value. If both are highest, the tokens are \emph{tied}. The GS and vLLM routines we study choose the tied token with the smallest index in the vocabulary.

Our goal is to accelerate the reference sampler while preserving its decisions. Let $R$ denote that sampler and $F$ its replacement. Given the same logits $z$ and random state $a$, we require
\begin{equation}
 \boxed{F(z,a)=R(z,a)}
 \label{eq:preserve}
\end{equation}
for every supported input. For vLLM this means returning the same token. GS also returns the winning score, so every bit of that score must match. If the sampler and trainer disagree, $F$ must reproduce each side's own result.

We compare latency on the same device and workload. One input row contains the 32-bit floating-point (FP32) logits for one decision. Each row needs at least one finite logit. The only other allowed value is $-\infty$, which excludes a token from selection.

\section{Method: Filtered Gumbel Sampling}
\label{sec:method}
\subsection{Which tokens can we safely skip?}
\label{sec:problem}
An estimate predicts a score. An upper bound tells us how high that score could be. In Figure~\ref{fig:overview}, the estimates put A ahead of B, but the bounds keep both in contention. Checking the original scores reveals that B wins. We can skip C through F because even their upper bounds fall below B's score.

The inner transformation in~\eqref{eq:ideal} satisfies $-\log(1-u)\ge u$ for $0<u<1$. Replacing it by $u$ increases the score because the outer function $-\log$ is decreasing. This gives a bound with one logarithm. Subtracting half the draw tightens it while preserving the inequality
\begin{equation}
 \underbrace{s_i}_{\text{full score}}
 \;\le\; \underbrace{z_i-\log U_i-U_i/2}_{b_i^{(1)}\text{ (tighter)}}
 \;\le\; \underbrace{z_i-\log U_i}_{b_i\text{ (basic)}} .
 \label{eq:upper}
\end{equation}
The subtraction can push a bound below the best score seen so far. That saves one full evaluation, but we pay for the subtraction on every token. Appendix~\ref{app:screening-proof} derives both bounds. Section~\ref{sec:mechanism} tests whether the savings justify the extra arithmetic.

\begin{figure*}[t]
\centering
\includegraphics[width=\textwidth]{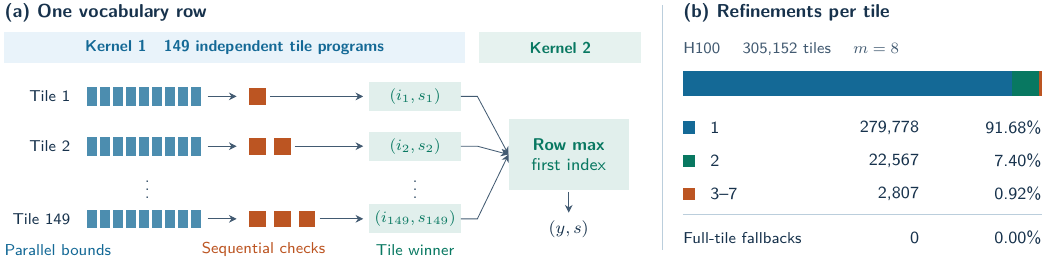}
\caption{\textbf{The sequential search stays inside each tile.} (a) At width 1,024, each of 149 programs finds a local winner. A second pass compares them. (b) In the H100 GS experiment with batch size 128 and a 16-bit projection, all 305,152 tiles finished within seven checks.}
\label{fig:tiles}
\end{figure*}

\subsection{How does the bound survive rounding?}
Equation~\eqref{eq:upper} assumes exact arithmetic. On a GPU, rounding a bound downward could eliminate the winner. In a two-token GS example, a shortfall of one FP32 step suffices to do so (Appendix~\ref{app:finite-domains}). We therefore need a bound on the score the program actually computes.

The program represents each draw using random bits. For token $i$, let $a_i$ denote these bits. The reference converts them into noise $G_{\src}(a_i)$. Write $\RN$ for rounding the sum to FP32. The stored score is
\begin{equation}
  S_i=\RN\bigl(z_i+G_{\src}(a_i)\bigr).
  \label{eq:source}
\end{equation}
To bound this score, we first bound the noise. The GPU approximates $-\log U_i$ with a fast base-two logarithm and multiplication by the rounded value of $-\log 2$. The tighter variant also subtracts half the draw. We then add a small positive amount, called a \emph{margin}, to cover possible rounding errors. Denote the result by $\widehat G(a_i)$.

Adding the same logit to both noise values and rounding both sums in the same way preserves their order. Thus the computed bound $B_i$ satisfies
\[
 \widehat G(a_i)\ge G_{\src}(a_i)
 \ \Longrightarrow\ 
 B_i=\RN\bigl(z_i+\widehat G(a_i)\bigr)\ge S_i .
\]
This lets us check the noise functions for all logits at once.

GS represents a 53-bit draw by its rounded distance to the nearer endpoint of $[0,1]$ and a branch indicating which endpoint is nearer. The distance is at most $1/2$. We add $2^{-14}$ to the basic bound and check every FP32 distance in $[2^{-54},1/2]$ on both branches (Appendix~\ref{app:finite-domains}).

The vLLM routine generates draws from 32 bits. We test both bounds with margin $2^{-16}$. Each implementation needs its own checks because a change in arithmetic can change the rounding (Section~\ref{sec:precision-cost}).

\subsection{How can the GPU search in parallel?}
\label{sec:gpu}
A single search would leave most GPU threads idle. We divide each row into tiles of $M$ consecutive tokens and search them independently. At width 1,024, 128 rows give the GPU $128\times149=19{,}072$ searches (Figure~\ref{fig:tiles}a).

Within each tile, threads compute the draws and bounds in parallel. They find the first token with the largest bound. The program reloads that token's logit and recreates its draw from the row's random state and the token index. Computing its full score is one \emph{refinement}.

Setting its bound to $-\infty$ lets another parallel maximum find the next candidate without sorting.

\begin{algorithm}[t]
\caption{Choosing a winner within one GS tile}
\label{alg:fgs}
\begin{algorithmic}[1]
\REQUIRE Tile $I$, logits $z$, random state $a$, budget $m$
\STATE In parallel for $i\in I$, form $a_i$ and $B_i$
\STATE $(j^\star,s^\star)\leftarrow(+\infty,-\infty)$
\FOR{$r=1,\ldots,m$}
  \STATE $i\leftarrow\min\argmax_{j\in I} B_j$
  \IF{$B_i<s^\star$}
    \STATE \textbf{break}
  \ENDIF
  \STATE Recreate $a_i$ and compute $S_i$ by~\eqref{eq:source}
  \STATE Update $(j^\star,s^\star)$ with $(i,S_i)$. Ties favor smaller indices
  \STATE $B_i\leftarrow-\infty$
\ENDFOR
\IF{$s^\star$ is finite and nonzero and $\max_{i\in I}B_i<s^\star$}
  \RETURN $(j^\star,s^\star)$
\ELSE
  \RETURN Reference result from evaluating the full tile
\ENDIF
\end{algorithmic}
\end{algorithm}

Algorithm~\ref{alg:fgs} sets a budget of $m$ refinements per tile. If an unchecked token can still win after $m$ checks, the GPU evaluates the full tile in parallel. This \emph{fallback} also handles zero and nonfinite maxima to preserve the exact score bits (Appendix~\ref{app:finite-contract}).

One GPU function, or \emph{kernel}, searches the tiles. A second compares tile winners. GS uses four groups of 32 threads per tile and one group per row for the final comparison.

\paragraph{Why keep candidates with equal bounds?}
An unseen token could tie and win on index. GS therefore requires the best score to exceed all remaining bounds. The vLLM filter only needs the token. It may stop on equality if every candidate that could tie has a larger index than the current winner.

\section{Theoretical Analysis}
\subsection{Can screening change the winner?}
We first analyze the strict stopping rule used for GS.
\begin{proposition}[Preserving the reference decision]
\label{prop:source}
Suppose both noise functions are finite and $\widehat G\ge G_{\src}$ on all reachable inputs. Both score additions use the same separate FP32 rounding. Each refinement reproduces the reference score bit for bit. Fallback and final selection follow the original maximum and tie rules. Then Algorithm~\ref{alg:fgs} followed by selection among tile winners satisfies~\eqref{eq:preserve} for any partition and search budget.
\end{proposition}
Under the strict GS test in Algorithm~\ref{alg:fgs}, all unseen scores are lower, so every tied winner has been checked. Appendix~\ref{app:screening-proof} proves that the score bits also match. The token-only shortcut above can leave a tie unseen, but that token loses on index.

\subsection{How many candidates need a full score?}
\label{sec:work}
To choose a budget, consider a search with no limit. Visit tokens in decreasing bound order until the best score exceeds all remaining bounds. The number $K$ of full evaluations counts exactly the tokens whose bounds reach the winning score.

\begin{theorem}[Work per tile]\label{thm:main-work}
Consider any tile with at least one finite logit. With independent continuous uniform draws and the basic bound in~\eqref{eq:upper}, the expected work in real arithmetic satisfies
\begin{equation}
 \E K\le C_\star=\tfrac32(1-e^{-2})<1.297 .
 \label{eq:constant}
\end{equation}
The mean reaches $C_\star$ exactly when three tokens have equal finite logits and all others are masked. For each integer $m\ge1$, $\Prob(K>m)\le 2e^{-m}-e^{-2m}$.
\end{theorem}

The first bound controls average work. The second limits the chance that a search will exceed its budget. Both also apply to the tighter screen because lowering a valid bound can only shrink the set of contenders (Appendix~\ref{app:ideal-proofs}).

In the ideal model the search evaluates $\min(K,m)$ scores. If $K>m$, fallback evaluates all $M$ scores, repeating the work on those already checked. The total count is $W=\min(K,m)+M\ind\{K>m\}$, where the indicator is one on fallback and zero otherwise. At width 1,024 and a budget of eight, the fallback probability is below $0.0671\%$ and the expected count is below 1.984.

These are ideal counts. Rounding margins can change which tokens survive. The GPU must also read logits, generate random bits and compare bounds. We measure how these costs affect the time to select a token.

\section{Experiments}
\label{sec:experiments}
We measure time per batch and check replay separately. We then vary the bound and budget to see when evaluating fewer scores saves time.

\subsection{Experimental design}
\paragraph{Why these models and inputs?}
We use Qwen2.5-0.5B-Instruct and Qwen2.5-1.5B-Instruct \cite{qwen2025}. This varies projection cost while holding vocabulary size at 151,936. We draw contexts from WikiText-2 \cite{merity2016} and LAMBADA \cite{paperno2016}. Each model--dataset pair defines one task with 128 hidden states from 16 documents. We sample over the full vocabulary at temperature one.

\paragraph{Replay tests.}
To test whether FGS preserves disagreements in GS, we compute logits twice from the same hidden states and weights. We run the output projection in FP32 and in 16-bit bfloat16 (BF16), converting the BF16 result to FP32. Small differences between the resulting logits can change the winner. For each projection, FGS and the original GS sampler from Reliquary \cite{fanucci2026} receive identical logits and the same public key for generating noise. We compare their tokens and winning scores.

For vLLM \cite{vllm2026}, we use documents disjoint from the GS inputs. We keep each token's random draw fixed and check whether FGS selects the same token as vLLM. We repeat this test separately with FlashInfer's own assignment of draws to tokens (Appendix~\ref{app:transfer}).

\paragraph{Comparisons.}
On an NVIDIA H100 80GB, we compare FGS with the original GS and vLLM routines (Table~\ref{tab:native}). In vLLM we change only the first step, which scores tokens within each tile. We preserve how vLLM indexes requests, combines tile winners and represents the output. We select tile widths on synthetic inputs.

To separate filtering from tuning, we also compare FGS with full GS evaluation after tuning each method's tile width independently. Table~\ref{tab:speed} reports this comparison on H100 and L4 alongside a separate vLLM-derived experiment. In that experiment we compare scoring rules within a common pair of GPU kernels. The matched reference scores every token. We hold fixed whether the compiler combines multiplication and addition into one instruction.

\paragraph{Timing.}
We time all GPU work from logits to output, including random draws, screening, fallback and selection of the final winner. A CUDA graph records 40 calls for replay without Python allocation overhead. Each paired group fixes the inputs and keys across methods. We randomize method order over seven rounds, take each method's median time per call within each group and report geometric means with equal weight per task. Appendix~\ref{app:experiments} details software revisions, input groups and timing.

\begin{table*}[t]
\centering\small
\caption{\textbf{Which optimizations preserve the original decision?} Within each group we keep the same assignment of random draws to tokens and require the same kind of output. Latencies are geometric means in $\mu$s per batch on H100. Speedup compares each row with its reference at $B=128$. The last columns count decisions that differ from the original sampler.}
\label{tab:native}
\setlength{\tabcolsep}{7pt}
\renewcommand{\arraystretch}{1.1}
\begin{tabularx}{\linewidth}{@{}Xrrrrrr@{}}
\toprule
& \multicolumn{3}{c}{Latency ($\mu$s) $\downarrow$} & Speedup $\uparrow$ & \multicolumn{2}{c}{Changes $\downarrow$}\\
\cmidrule(lr){2-4}\cmidrule(l){6-7}
Implementation & $B=1$ & $B=16$ & $B=128$ & $B=128$ & Replay & Near ties\\
\midrule
\multicolumn{7}{@{}l}{\textbf{A}\quad Gumbel Substitution \cite{fanucci2026} \enspace $\cdot$ \enspace 16,384 token and score comparisons}\\
Original GS sampler & 6.08 & 21.50 & 137.76 & $1.000\times$ & Ref. & ---\\
\rowcolor{FGSBlue!7}\textbf{FGS for GS} & 5.47 & 15.27 & 91.05 & $\mathbf{1.513\times}$ & \textbf{0} & ---\\
\midrule
\multicolumn{7}{@{}l}{\textbf{B}\quad vLLM \cite{vllm2026} \enspace $\cdot$ \enspace 5,120 token comparisons and 2,048 near ties}\\
Original vLLM sampler & 4.39 & 13.13 & 77.28 & $1.000\times$ & Ref. & Ref.\\
Direct approximation & 3.97 & 9.74 & 48.30 & $1.600\times^{\dagger}$ & 0 & 1,233\\
Clamped \texttt{log1p} & 4.81 & 12.89 & 74.16 & $1.042\times^{\dagger}$ & 0 & 448\\
Two logarithms with margin & 4.75 & 13.09 & 77.65 & $0.995\times$ & 0 & 0\\
FGS with the basic bound & 4.82 & 12.00 & 66.50 & $1.162\times$ & 0 & 0\\
\rowcolor{FGSBlue!7}\textbf{FGS for vLLM (tighter bound)} & 4.50 & 11.62 & 66.27 & $\mathbf{1.166\times}$ & \textbf{0} & \textbf{0}\\
\bottomrule
\end{tabularx}
\par\vspace{3pt}
\begin{minipage}{\linewidth}\footnotesize
$\dagger$ These faster approximations changed decisions on constructed near ties. The counts do not estimate error rates on natural text. A dash indicates that the test does not apply. The GS replay preserves all 85 disagreements between projection precisions. Appendix~\ref{app:native} gives the vLLM protocol. Appendix~\ref{app:transfer} reports the separate FlashInfer experiments.
\end{minipage}
\end{table*}

\subsection{How much time does filtering save?}
At batch size $B=128$ on H100, FGS reduces GS latency from $137.76$ to $91.05\,\mu$s per batch (Table~\ref{tab:native}A). Tuning the tile width for full evaluation barely changes the baseline. Speedups over tuned GS range from $1.507\times$ to $1.517\times$ across the four tasks.

On H100, adding the filter to vLLM reduces latency from $77.28$ to $66.27\,\mu$s at $B=128$ ($1.166\times$). FGS is faster in all 16 paired groups at $B=128$ and all 32 at $B=16$. At $B=1$ it wins only 9 of 64 comparisons, and the original routine is slightly faster overall. On L4, both GS and the separate vLLM-derived implementation benefit from filtering at $B=16$ but gain little at $B=128$ (Table~\ref{tab:speed}).

\begin{figure}[t]
\centering
\includegraphics[width=3.21in]{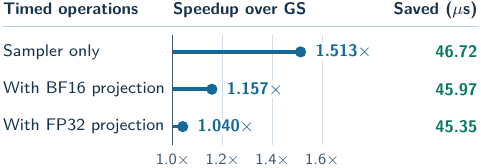}
\caption{\textbf{Including the projection reduces the relative speedup.} GS on H100 at $B=128$. We report geometric mean speedups over tuned GS and mean paired savings per batch. Sampling alone uses stored logits from a BF16 projection and four key groups per task. Combined timings include projection and conversion with one group per task.}
\label{fig:gs-performance}
\end{figure}

\paragraph{How much survives the output projection?}
We also start timing before the output projection to include the cost of computing logits (Figure~\ref{fig:gs-performance}). FGS saves about $46\,\mu$s per batch in all three measurements. With the more expensive FP32 projection, sampling accounts for a smaller share of the total and the speedup falls to $1.040\times$. These combined timings are descriptive and exclude the rest of decoding.

\subsection{Where does the vLLM speedup come from?}
\label{sec:native}
To test whether fast arithmetic alone explains the gain, we build a filter that approximates both logarithms and adds a margin to bound the reference transform. All three filters use identical draws, the same margin and tiles of width 1,024. They also share the search and final selection steps.

At $B=128$ on H100, the two-logarithm filter takes $77.65\,\mu$s, nearly as long as the original vLLM routine. Switching to the basic one-logarithm bound accounts for most of the gain, reducing latency to $66.50\,\mu$s. The tighter bound saves another $0.23\,\mu$s. It beats the two-logarithm control in all 16 groups ($1.172\times$ overall).

\subsection{Does filtering preserve the original decision?}
\label{sec:precision-cost}
\paragraph{Does FGS preserve genuine disagreements?}
We replay 16 draws per hidden state at both projection precisions. GS selects different winners in 85 of 8,192 pairs. FGS preserves all 85 disagreements. On each GPU it reproduces every token and every bit of the winning FP32 score in 16,384 decisions. We also compare which pairs agree and rescore each proposal to compute the gap in Section~\ref{sec:replay}. Both results match bit for bit. We report counts per device because both GPUs use the same states and keys.

\paragraph{Can one repeatable sampler replace another?}
To test whether matching seeds suffices for replay, we give vLLM and FlashInfer 0.6.3 identical logits and integer seeds. Each library repeats all 5,120 choices, yet they disagree on 3,494. The libraries assign draws differently. This comparison measures the effect of switching libraries and cannot estimate sampling error (Appendix~\ref{app:transfer}).

\paragraph{What happens when two scores nearly tie?}
All variants in Table~\ref{tab:native}B match vLLM on 5,120 draws from real model outputs. To expose rounding differences, we then choose two logits whose difference nearly cancels the difference in Gumbel noise. Ranking approximate scores directly takes $48.30\,\mu$s at $B=128$ on real inputs but changes 1,233 of 2,048 constructed decisions. Using the library function \texttt{log1p} and capping the draw below one to avoid $\log 0$ changes 448. All three filters preserve every choice. These cases cannot tell us how often rounding changes a token in generated text.

\paragraph{Numerical checks.}
To check that rounding preserves the bound, we tested 889,192,450 combinations of GS branch and input on each GPU. The bound held throughout, with a minimum observed margin of $5.53\times10^{-5}$. For the vLLM-derived kernels, we checked both bounds with separate and combined multiply-add instructions on both GPUs. We inspected the compiled GS arithmetic on both devices and the derived kernels on H100 (Appendix~\ref{app:finite-contract}).

For the original vLLM interface, we ran a separate H100 check on 276,824,065 FP32 inputs. Both bounds and the two-logarithm control passed (Appendix~\ref{app:native}). These tests establish the numerical premise for the expressions checked. Other builds require fresh checks.

\begin{figure*}[t]
\centering
\includegraphics[width=\textwidth]{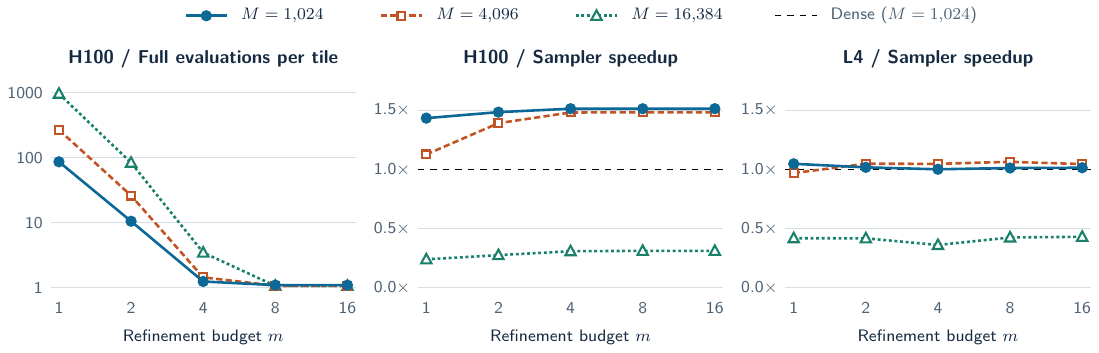}
\caption{\textbf{Fewer full evaluations need not reduce latency.} We vary the refinement budget $m$ and tile width $M$ in a separate GS run at batch size 128 on logits from a BF16 projection. The left panel shows the mean number of full evaluations per tile on a log scale, counting repeated and padded positions on fallback. The center and right panels show speedup over full evaluation at the previously selected width of 1,024 on each GPU. All points use the same four tasks and four key groups per task within each device.}
\label{fig:gs-budget-sweep}
\end{figure*}

\subsection{When do fewer evaluations save time?}\label{sec:mechanism}
\paragraph{Tightening the bound.}
The correction in~\eqref{eq:upper} subtracts $U_i/2$ for every token. We ask whether the candidates it rules out justify this extra work. In a post hoc comparison of the two vLLM-derived bounds, we fix tile width on each GPU and enable fused multiply-add instructions. On H100 at batch size 16, the tighter bound reduces full evaluations per tile from 1.094 to 1.023. It is faster in all 32 paired groups, reducing aggregate latency by $3.78\%$ (Table~\ref{tab:precision}). On L4 at width 4,096, the count falls from 1.077 to 1.019, yet latency stays near $24.9\,\mu$s.

\paragraph{Testing the predicted worst case.}
We give three active tokens equal logits and mask the rest of each tile. This maximizes the \emph{mean} uncapped count in Theorem~\ref{thm:main-work}. With a budget of eight, we measure 1.29633 full evaluations per tile over 262,144 tiles on each device, close to the ideal 1.29700. To make fallback possible, we keep the budget at eight and increase the number of equally weighted tokens to nine. The continuous model predicts 53.24 fallbacks. We observe 51 on each device using shared keys. These controlled tests compare finite arithmetic with ideal predictions without assuming uniform weights in real model outputs.

\paragraph{How many checks should we allow?}
We vary $m$ in a separate run on the original GS inputs (Figure~\ref{fig:gs-budget-sweep}). At width 1,024 on H100, 91.68\% of tiles finish after one of eight allowed refinements (Figure~\ref{fig:tiles}b). Allowing just one forces the remaining 25,374 of 305,152 tiles to recompute every score, raising the mean count to 86.15. Four refinements leave 45 fallbacks. Eight leave none and reduce the mean count to 1.094. Latency stays near $92\,\mu$s for budgets four through sixteen, so eight allows longer searches at little additional cost on this workload.

\paragraph{Why not use wider tiles?}
At $m=8$ on H100, increasing tile width from 1,024 to 16,384 reduces full evaluations per tile from 1.094 to 1.064 but raises latency from $91.77$ to $445.96\,\mu$s. At the largest width, some intermediate values no longer fit in the GPU's fast storage locations, called registers. The compiler reports this as register spilling. We have not isolated its contribution to the slowdown. At the original widths, this run gives speedups of $1.513\times$ on H100 and $1.064\times$ on L4. The small L4 gain varies across runs (Appendix~\ref{app:budget}).

\paragraph{When does screening add overhead?}
FlashInfer 0.6.3 already uses fast logarithms. On H100, a parallel variant of FGS preserves its draws and tie rule, matching all 5,120 replay decisions. With the same parallel layout, computing every score is faster in all 112 paired groups. At $B=128$, full evaluation takes $56.32\,\mu$s versus $70.36\,\mu$s for the tighter filter. The extra checks cost more than they save here (Appendix~\ref{app:transfer}).

\section{Conclusion}
\label{sec:conclusion}
FGS uses a fast logarithm to identify which tokens can still win. The original arithmetic decides between them. Keeping each search local and short allows the GPU to process many such groups in parallel. FGS preserves the original GS disagreements and accelerates both GS and vLLM at larger batches on H100. The benefit depends on the reference arithmetic and the available parallelism. Our tests cover two models sharing a vocabulary. It remains open how much time FGS saves when projection and sampling share a kernel or when deployed in a full serving system.

\section*{Code Availability and Reproducibility}
We plan to release the implementation and experiment scripts on GitHub after cleanup and documentation. The appendices give the proofs, numerical checks, implementation revisions and experimental protocols. AI tools assisted with manuscript preparation and mathematical analysis.

\FloatBarrier
\bibliographystyle{plainnat}

\bibliography{references}
\clearpage
\appendix
\section{Proofs of Correctness and Work Bounds}
\label{app:ideal-proofs}

\begingroup
\setlength{\abovedisplayskip}{5pt plus 1pt minus 1pt}
\setlength{\belowdisplayskip}{5pt plus 1pt minus 1pt}
\setlength{\belowdisplayshortskip}{4pt plus 1pt minus 1pt}
\subsection{Safe Screening}\label{app:screening-proof}
How much can we subtract from the basic bound without ruling out the winner? For a draw $0<u<1$, the gap between the basic bound and the full score in~\eqref{eq:ideal} is $\log\bigl([-\log(1-u)]/u\bigr)$. The ratio inside this logarithm is the average of the convex function $t\mapsto 1/(1-ut)$ over $[0,1]$. By Jensen's inequality, the average is at least the value at the midpoint,
\[
 \frac{-\log(1-u)}{u}=\int_0^1\frac{dt}{1-ut}\ge\frac{1}{1-u/2}.
\]
Taking logarithms gives a gap of at least $-\log(1-u/2)$. Since $\log(1-u/2)\le-u/2$, we can safely subtract $u/2$ as in~\eqref{eq:upper}. This argument assumes real arithmetic. Appendix~\ref{app:finite-contract} checks the noise bounds used on the GPU.

\begin{proof}[Proof of Proposition~\ref{prop:source}]
Fix the logits and random state. Adding the same logit to the two noise values and rounding both sums to FP32 preserves their order. Thus $S_i\le B_i$ for every unvisited token, including a masked token, for which both values are $-\infty$.

If Algorithm~\ref{alg:fgs} returns without fallback, the best score $s^\star$ seen so far exceeds every remaining bound. Every unvisited token therefore satisfies $S_i\le B_i<s^\star$. The strict inequality rules out even an unseen tie. The search has checked every maximizer, so it returns the smallest tied index. The score bits also match because the test requires a finite, nonzero maximum, which has a unique FP32 representation.

If the test fails, the tile uses the reference computation. A zero maximum or a fully masked tile triggers fallback. GS treats $-0$ and $+0$ as equal for the index but prefers $+0$ for the score~\cite{nvidia2024}. The first maximizing token can therefore have score $-0$ even when GS returns $+0$.

Every tile now supplies the reference index and score. In the absence of NaNs, taking the maximum across tiles preserves the same preference for $+0$. The smallest index among tied tile winners is the first global maximizer. This holds for any partition and budget.
\end{proof}

\subsection{Proof of Theorem~\ref{thm:main-work}}
Fix the logits in one tile. We now use real arithmetic, independent continuous uniform draws and the basic bound in~\eqref{eq:upper}. Let $K$ count refinements with no budget limit. We need both the mean of $K$ and the probability that $K>m$. In this model, $K>m$ triggers a full evaluation of the tile.

\paragraph{Which tokens need a full score?}
The search visits tokens in decreasing order of their bounds. All tokens whose bounds reach the winning score come first, including the winner itself. While any such token remains, the best score seen so far cannot strictly exceed its bound. Once they have all been visited, the search has found the winning score and every remaining bound is lower.

The winning score depends on all the draws. To compute visit probabilities, we turn this maximum into the earliest of several independent arrival times. Keep only the $n\ge1$ active tokens, those with finite logits. Write $c=\log\sum_{j=1}^n e^{z_j}$ and let $p_i=e^{z_i}/\sum_{j=1}^n e^{z_j}$ be token $i$'s share of the total weight. Since $z_i=c+\log p_i$, we can absorb the weight into the argument of the outer logarithm in~\eqref{eq:ideal}. Define the arrival time $T_i$, its lower bound $A_i$ and the first arrival $T$ by
\[
 T_i=\frac{-\log(1-U_i)}{p_i},\qquad
 A_i=\frac{U_i}{p_i},\qquad T=\min_i T_i.
\]
Now $s_i=c-\log T_i$ and $b_i=c-\log A_i$. The earliest arrival wins, and a bound reaches the winning score $c-\log T$ exactly when $A_i\le T$. Thus
\begin{equation}
 K=\sum_i\ind\{b_i\ge\max_j s_j\}=\#\{i:A_i\le T\}.
 \label{eq:count}
\end{equation}
The first equality uses only the search order and validity of the bounds. Tightening a bound cannot increase $K$, even if the visit order changes.

For example, take three equal weights and draws $(0.20,0.21,0.80)$. The first token wins at time $T=-3\log(0.80)\approx0.6694$. The lower bounds on arrival times are $0.60$, $0.63$ and $2.40$. Even after scoring the winner, the search must check the second token because $0.63<T$ still allows an earlier arrival. It skips the third, so $K=2$.

For $t\ge0$, the event $T_i\ge t$ means $U_i\ge1-e^{-p_it}$ and has probability $e^{-p_it}$. Thus the times are independent exponentials of rates $p_i$. To find token $i$'s visit probability, fix its draw $U_i=u$~\cite{cohen2008}. Since $-\log(1-u)>u$, its own arrival satisfies $T_i>u/p_i$. The only remaining requirement in~\eqref{eq:count} is that every other arrival be at least $u/p_i$. Multiplying their probabilities adds their rates, which sum to $1-p_i$.

Averaging over $u$ gives the visit probability $f(p)$ for a token of weight $p$. A sole active token is always visited, so $f(1)=1$. For $0<p<1$,
\begin{equation}
 f(p)=\int_0^1 e^{-(1-p)u/p}\,du
 =\frac{p}{1-p}\bigl(1-e^{-(1-p)/p}\bigr).
 \label{eq:mean}
\end{equation}
Summing the visit probabilities gives $\E K=\sum_i f(p_i)$, even though the visits depend on the same winning time.

\paragraph{Why three equal weights maximize the mean.}
Three weights of $1/3$ give $3f(1/3)=C_\star$. Could unequal weights or more tokens require more work? If $f$ were concave, Jensen's inequality would bound the sum by $nf(1/n)$ for each $n$, leaving only equal weights to consider. To see why this fails, write $x=(1-p)/p$ and differentiate~\eqref{eq:mean} twice to obtain
\[
 (1-p)^3f''(p)=2-e^{-x}(2+2x+x^2+x^3).
\]
As $p$ tends to zero, $x$ tends to infinity and the right side tends to $2$, so $f$ is convex near zero.

We split at $p=1/4$, or $x=3$. This cutoff lets us use concavity for larger weights and bound the contribution of smaller weights in proportion to their total mass. To check concavity for $1/4\le p<1$, multiply the expression for $(1-p)^3f''(p)$ by the positive factor $e^x/x^3$. Expanding $e^x$ gives
\[
 2\sum_{j\ge3}x^{j-3}/j!-1.
\]
This is increasing on $(0,3]$ and is negative even at $3$, since $e^3<22$. Thus $f$ is strictly concave on $[1/4,1]$, using continuity at $1$.

For $p<1/4$, consider the visit probability per unit weight,
\[
 \frac{f(p)}p=g(x)=\frac{(1+x)(1-e^{-x})}{x},\qquad x>3.
\]
Here $x^2g'(x)=(1+x+x^2)e^{-x}-1$ is negative at $3$ and decreases thereafter, since its derivative is $x(1-x)e^{-x}$. Hence $f(p)\le g(3)p<1.268p$. The resulting bound depends only on the total mass of the small weights, however many there are.

Let $d$ count the weights at least $1/4$. At any point $r$ inside the concave interval, the tangent line $Ap+B$ bounds all $d$ terms from above. Its slope is $A=f'(r)$ and its intercept is $B=f(r)-Ar$. If the slope $A$ exceeds $1.268$, each small term lies strictly below $Ap$ alone. Summing gives
\[
 \E K\le A\sum_i p_i+dB=A+dB.
\]
The sign of the intercept determines whether more large weights raise or lower this bound.

For $d\ge3$, choose the tangent at $p=1/3$ to match the mean for three equal weights. With $b=e^{-2}$, its slope and intercept are
\[
 A=\tfrac94(1-3b)>1.268,\quad B=(7b-1)/4<0.
\]
Thus $\E K\le A+3B=3f(1/3)=C_\star$. Equality requires $d=3$ because $B<0$. Every small weight would make the sum strictly smaller, and strict concavity allows equality with the tangent only at $1/3$.

For $d\le2$, the negative intercept would give a bound above $C_\star$. Moving the point of tangency to $3/8$ makes the intercept positive while keeping the slope above $1.268$. With $a=e^{-5/3}$, we get
\[
 A=\tfrac{64}{25}(1-8a/3)>1.268,\quad B=(49a-9)/25>0.
\]
Now $\E K\le A+2B<1.292<C_\star$. Hence the mean reaches $C_\star$ exactly when three logits are finite and equal and all other tokens are masked.

All numerical comparisons above can be checked with rational arithmetic. For $S_k(x)=\sum_{j=0}^k(-x)^j/j!$, the sign of the Taylor remainder gives $S_{13}(x)<e^{-x}<S_{12}(x)$ at $x=5/3,2,3$. In particular, $S_{13}(2)>203/1500$ gives $C_\star<1.297$.

\paragraph{How often does the search exceed its budget?}
The winner always needs one refinement. Thus $K>m$ means that the search visits at least $m$ losing tokens. To count them jointly, we fix both the first arrival time $T$ and the winner $J=\argmin_i T_i$. This fixes the threshold for every visit and leaves a separate constraint on each losing draw.

For token $j$ to win at time $t>0$, its arrival has density $p_j e^{-p_jt}$ and every other arrival must exceed $t$. The joint density of $(T,J)$ at $(t,j)$ is therefore $p_j e^{-t}$. Summing over $j$ gives $T\sim\mathrm{Exp}(1)$. Given $T=t,J=j$, the only restriction on each loser $i$ is $T_i>t$. The losing draws thus remain independent, each uniform on $[1-e^{-p_it},1]$.

By~\eqref{eq:count}, a loser is visited if $U_i\le p_it$. Write $x=p_it$. The allowed interval has length $e^{-x}$. Since its lower endpoint $1-e^{-x}$ is at most $x$, the part above $x$ has length $\max(1-x,0)$. The probability of visiting the loser is therefore
\[
 q(x)=1-\max(1-x,0)e^x.
\]
Consequently, $L=K-1$ is conditionally a sum of independent Bernoulli variables with probabilities $q(p_it)$ for $i\ne j$.

To bound the chance of many visits, consider $e^{2L}$, which is at least $e^{2m}$ when $L\ge m$. In this product each loser contributes a factor $e^2$ with probability $q(x)$ and a factor $1$ otherwise. The choice of exponent $2$ lets us bound the mean factor by an exponential in the loser's weight. For every $x\ge0$,
\[
 1+(e^2-1)q(x)\le e^{2x}.
\]
For $x\ge1$ the left side is $e^2$. For $0\le x\le1$, substitute $q(x)$ and divide the difference between right and left by $2e^{1+x}$. The required inequality becomes $\sinh(1-x)\le(1-x)\sinh(1)$. This holds because $\sinh$ is convex on $[0,1]$ and lies on or below the line joining its endpoint values.

Conditional independence lets us multiply the average factors. Adding their exponents uses only the total weight $1-p_j$ of the losers and gives
\[
 \E[e^{2L}\mid T=t,J=j]\le e^{2(1-p_j)t}\le e^{2t}.
\]
For each integer $m\ge1$, Markov's inequality now bounds the conditional probability of $L\ge m$ by $\min(1,e^{2(t-m)})$. This bound is the same for every winner. It reaches $1$ at $t=m$. Splitting the integral over $T$ at this point gives
\begin{align*}
 \Prob(K>m)
 &\le\int_0^m e^{2(t-m)}e^{-t}\,dt+\int_m^\infty e^{-t}\,dt\\
 &=2e^{-m}-e^{-2m}.
\end{align*}
\noindent This proves the bound for every tile size and weight vector.\nobreak\hfill$\square$

\paragraph{Equal weights and the cost of fallback.}\label{app:equal-weights}
For the basic bound, the exponential rate is sharp when the tile size may vary. Take $n=m+1$ active tokens of equal weight $1/n$. With probability $e^{-n}$, every draw satisfies $U_i\ge1-e^{-1}$. Then $A_i<n\le T$ for every token. The search must visit all $n$ tokens, so $\Prob(K>m)\ge e^{-(m+1)}$.

For the controlled experiment in Table~\ref{tab:budget-control}, we need the actual fallback probability in this model. With $n=m+1$, the search exceeds its budget exactly when it visits all $n-1$ losers. Given the winner and its arrival time $t$, these visits are independent and each has probability $q(t/n)$. Averaging their product over the winning time gives
\begin{equation}
 P_n=\int_0^\infty e^{-t}q(t/n)^{n-1}\,dt .
 \label{eq:app-equal-fallback}
\end{equation}
Here $K=m+1$ on fallback. After $m$ checks, the GPU evaluates all $M$ positions, repeating the checks. Otherwise the budget leaves the count unchanged. Thus the capped count $W=\min(K,m)+M\ind\{K>m\}$ exceeds $K$ by $M-1$ on fallback, giving the ideal prediction $\E W=n f(1/n)+(M-1)P_n$.

\par\endgroup
\section{Numerical Validation}\label{app:finite-contract}
\subsection{Checking the Noise Bound on the GPU}\label{app:finite-domains}

\paragraph{Which bits must match?}
Gumbel Substitution (GS) selects the winning token and computes the bits of the winning score separately. Given logits $z$ and random state $a$, GS uses the FP32 scores $S_i$ in~\eqref{eq:source} to return $R(z,a)=(y,s)$ with
\[
 y=\min\argmax_i S_i,\qquad s=\operatorname{max}_{\src}(S).
\]
The index $y$ is the smallest vocabulary index among the maximizers. The reference maximum operation $\operatorname{max}_{\src}$ determines the bits of $s$. FP32 represents zero with either sign. If both $-0$ and $+0$ attain the maximum, they tie for the index, but $s=+0$. In this case, copying the selected token's score would give the wrong sign if $S_y=-0$. The GS filter therefore evaluates the full tile whenever the maximum is zero. The vLLM routine returns only $y$.

\paragraph{How can one rounding step change the winner?}
Consider screening with the basic bound in~\eqref{eq:upper} without a margin. Write $v_i$ for the draw used to screen token~$i$ and $\rho=\RN$ for rounding to the nearest FP32 value. Rounding first the noise and then the sum gives the estimate $\rho(z_i+\rho(-\log v_i))$.

We replayed GS on a CPU with separate multiply and add operations, key $8056577797404747$ and logits $(-30,-0.3600046634674072)$. The estimates put token~1 first. Its GS score of $0.87459099$ exceeds token~0's estimate of $0.87458992$. Treating the estimate as an upper bound would end the search here. Yet token~0 wins with $0.87459183$ (scores rounded for display).

The error precedes the logit addition. At $v_0=703\cdot2^{-54}$ the estimated noise has FP32 bit pattern \texttt{0x41f6ff29}. The GS noise is one representable step higher, \texttt{0x41f6ff2a}. Adding $-30$ leaves the two scores on opposite sides of token~1's score.

\paragraph{What the GPU checks establish.}
Proposition~\ref{prop:source} requires the computed noise bound $\widehat G$ to reach or exceed the reference noise $G_{\src}$ on every draw. Adding the same logit and rounding each sum to FP32 preserves this order. Checking the noise alone therefore covers every supported logit.

The screen approximates the negative natural logarithm using a hardware base-two logarithm and a separately rounded multiplication by the FP32 value of $-\log 2$. It then adds the margin and rounds again. The tighter variant subtracts half the draw before adding the margin.

On H100 and L4 we compared each compiled bound with its reference at every FP32 value in the corresponding interval below. GS stores the distance $t$ to the nearer endpoint of $[0,1]$. We checked the basic bound at every $t$ for both choices of endpoint. For the vLLM-derived kernels we checked both bounds at each rounded draw $u$ with multiply-add fusion enabled and disabled. Fusion rounds a product and sum together, which can change the result. Appendix~\ref{app:native} reports the separate H100 check for the original vLLM interface.

The margin is the amount added during screening. The minimum gap is the smallest observed difference $\widehat G-G_{\src}$ after rounding.
\begin{center}
\small\setlength{\tabcolsep}{4pt}
\begin{tabular*}{\linewidth}{@{\extracolsep{\fill}}lrr@{}}
\toprule
& GS & vLLM-derived\\
\midrule
Input interval & $[2^{-54},1/2]$ & $[2^{-33},1]$\\
Values per check & $444{,}596{,}225$ & $276{,}824{,}065$\\
Checks per GPU & 2 branches & 2 bounds $\times$ 2 settings\\
Margin & $2^{-14}$ & $2^{-16}$\\
Minimum gap & $29\cdot 2^{-19}$ & $6\cdot 2^{-19}$\\
\bottomrule
\end{tabular*}
\end{center}
Both noise values were finite and the gaps were positive throughout. It remains to show that every draw maps into the tested intervals.

\paragraph{Why the GS interval covers every draw.}
The SplitMix mapping~\cite{fanucci2026} produces a 53-bit integer $0\le\eta<2^{53}$ representing the point $(2\eta+1)2^{-54}$. GS records which endpoint of $[0,1]$ is nearer and computes the distance to it. In units of $2^{-54}$, this distance is
\[
 q=\begin{cases}
  2\eta+1 & \text{if }\eta<2^{52},\\
  2^{54}-2\eta-1 & \text{otherwise}.
 \end{cases}
\]
On either branch $q$ is odd and $1\le q<2^{53}$. FP32 retains only 24 significant binary digits, so the conversion can round the distance.

GS splits $q$ into three 18-bit pieces, denoted locally by $a,b,c$, so that $q=2^{36}a+2^{18}b+c$. Each piece converts exactly to FP32, and scaling by the indicated powers of two is exact. The two sums round separately, giving the stored distance
\begin{equation}
 t=2^{-54}\rho\bigl(\rho(2^{36}a+2^{18}b)+c\bigr).
 \label{eq:app-gs-tail}
\end{equation}
The inner sum is at most $q$, so rounding keeps it at or below the representable value $2^{53}$. Even at $2^{53}$, adding $c$ cannot reach the midpoint to the next FP32 value. The midpoint lies $2^{29}$ higher, whereas $c<2^{18}$. Also, $c\ge1$ because $q$ is odd. The outer rounded sum thus lies in $[1,2^{53}]$, giving $2^{-54}\le t\le1/2$ on both branches.

\paragraph{How the two branches use the distance.}
In exact arithmetic the inner logarithm uses the point and screening uses its complement. GS forms their FP32 approximations $x$ and $v$ directly from $t$. This matters when $1-t$ rounds to one, since subtracting the rounded value from one would give zero. GS also tracks a correction $c_x$ for the inner logarithm.
\begin{itemize}
\item Near zero ($\eta<2^{52}$), the reference uses $x=t$ and $c_x=0$. Screening uses $v=\rho(1-t)$.
\item Near one ($\eta\ge2^{52}$), screening uses $v=t$. The reference sets $x=\rho(1-t)$ and computes $c_x=\rho(-t-\rho(x-1))$. This compares the intended displacement $-t$ with the displacement retained in $x$. If $x=1$, the correction is $-t$.
\end{itemize}
GS adds $c_x/x$ to the inner logarithm. For corrected value $\ell$, it evaluates $-\log(-\ell)$ in the original non-fused order. Thus $t$ and the branch determine both noise computations.

\paragraph{Why the vLLM-derived interval includes one.}
The vLLM-derived sampler converts a 32-bit hash $h$ to $u=\rho((h+1/2)2^{-32})$~\cite{vllm2026}. At $h=0$ the draw is $2^{-33}$. At $h=2^{32}-1$ the value just below one rounds to one. Monotonicity places every draw in the tested interval.

At $u=1$, directly computing $\log(1-u)$ would take the logarithm of zero. For $u\ge1/4$ the reference avoids this by computing $\log(\max(1-u,2^{-24}))$. For $u<1/4$ it uses its degree-eight polynomial. Both branches approximate $-\log(1-u)$ subject to this floor. For the resulting positive value $w$, the noise is $-\log w$.

\subsection{Matching the Checked Arithmetic to the Kernels}\label{app:production-arithmetic}
The exhaustive checks establish the inequality for the expressions we ran. A sampling kernel could still round a value differently or break ties incorrectly. To compare the kernel operations with the checks, we inspected the NVIDIA Parallel Thread Execution (PTX) instructions generated by Triton 3.1.0 and CUDA 12.4. PTX is an intermediate representation of the GPU program.

\paragraph{GS.}
On both GPUs the GS reference and filtered kernels use the same hash and the conversion in~\eqref{eq:app-gs-tail}. At the originally selected tile widths, all 14 PTX files matched their recorded file hashes. We compared all 198 scalar and vector instances of the software logarithm across the reference, bound checks and selected kernels. After simplifying verified integer identities and accounting for bits known to be zero, all instances used the same arithmetic operations with the same dependencies.

We also checked that each score addition rounds separately to the nearest FP32 value. Early exit requires the best score to exceed all remaining bounds. A zero or nonfinite maximum triggers full evaluation, and ties favor the smallest index.

\paragraph{Can division erase a small correction?}
The PTX divisions we inspected treat subnormal values as zero. In FP32 these are nonzero values of magnitude below $2^{-126}$. We checked that neither the inputs nor the results of the divisions can enter this range.

One division in the software logarithm operates on the significant digits after separating out the input's power of two. Nonzero numerators have magnitude at least $2^{-24}$ and denominators are near two. Even the smallest nonzero quotient is well above $2^{-126}$ in magnitude.

The other division forms $c_x/x$. The first branch has zero numerator and $x=t\ge2^{-54}$. On the second branch, $x\in[1/2,1]$. FP32 values are spaced $2^{-77}$ apart at $2^{-54}$, with spacing doubling at each higher power of two. Every tested $t$ is therefore a multiple of $2^{-77}$. On this branch $x$ is a multiple of $2^{-24}$, so $x-1$ is exact and also a multiple of $2^{-77}$. If the two displacements differ, their difference has magnitude at least $2^{-77}$. Rounding to form $c_x$ preserves this lower bound. Dividing by $x\le1$ cannot reduce the magnitude. All nonzero operands and quotients are therefore normal.

\paragraph{vLLM-derived sampler.}
On H100 we matched the vLLM-derived screening operations to the bound checks. We inspected full scoring, refinement and fallback under both fusion settings. Even when internal multiply-adds are fused, the final score addition remains separate.

The token-only output permits one additional stopping rule. When the largest remaining bound equals the best score, only tokens at that bound can tie. If they all have larger indices than the current winner, none can change $y$. The kernel may then stop even though an unseen tie could change the sign of a zero maximum.

\paragraph{Scope.}
These checks cover FP32 scoring in~\eqref{eq:source}. They exclude undefined numerical values (NaNs) and direct sampling in the 16-bit formats BF16 and FP16. Changes to the arithmetic, hardware or compiler require fresh checks. Inspection of PTX does not verify the compiler or the final machine code.

\section{Experimental Design and Detailed Results}\label{app:experiments}

\subsection{Inputs and reference implementations}

\paragraph{Choosing inputs for timing and replay.}
For each text prefix, the model's output layer (the \emph{head}) projects a hidden state to one logit per token. The 0.5B and 1.5B Qwen2.5-Instruct models share a vocabulary of 151,936 tokens. Switching models changes projection cost while keeping the number of candidates fixed. WikiText-2 and LAMBADA supply prefixes for timing and replay. We do not evaluate task accuracy.

Within each dataset we keep test documents of at least 256 characters and number them from zero. Gumbel Substitution (GS) uses documents $0,4,\ldots,60$. The vLLM experiments use documents $128,132,\ldots,188$. Neither the row identifiers nor the text hashes overlap between the two sets. We process up to 256 tokens per document and keep the last eight normalized hidden states. Each model--dataset pair, which we call a \emph{task}, thus supplies 128 rows from 16 documents.

\paragraph{Controlling numerical variation.}
To isolate the effect of projection precision in GS, both heads start from the same hidden states and weights stored in bfloat16 (BF16). Head $p$ multiplies in 32-bit floating point (FP32) with TensorFloat-32 disabled. Head $q$ produces BF16 logits and converts them to FP32. The sampler thus receives FP32 logits in both cases, but conversion cannot undo earlier rounding.

The inputs can also vary across GPUs. In GS, checksums of the $p$ logits agree across devices, but those of the $q$ logits differ. In the vLLM-derived study we regenerate the hidden states on each device. We therefore compare samplers on identical inputs within each GPU before comparing trends across GPUs.

The two-device studies use an NVIDIA H100 80GB HBM3 and an NVIDIA L4 with PyTorch 2.5.1+cu124, Triton 3.1.0 and CUDA 12.4. Table~\ref{tab:asset-pins} lists the model, dataset and code revisions.

The GS reference generates a 53-bit draw with SplitMix, rounds floating-point operations separately and breaks ties in favor of the smallest token index. We check the selected index and every FP32 bit of the maximum. In the vLLM-derived kernels we check only the index. We hold fixed the 32-bit Murmur hash, the mapping of rows and seeds to draws, and the tie rule. The matched reference and \FGS{} also share the compiler setting for \emph{fusion}, which allows multiplication and addition to share a single rounding. Appendix~\ref{app:native} tests the original vLLM sampling interface on H100.

\begin{table*}[t]\centering\small
\begin{tabular}{ll}\toprule Asset & Pinned revision\\\midrule
Qwen/Qwen2.5-0.5B-Instruct & \texttt{7ae557604adf67be50417f59c2c2f167def9a775}\\
Qwen/Qwen2.5-1.5B-Instruct & \texttt{989aa7980e4cf806f80c7fef2b1adb7bc71aa306}\\
Salesforce/wikitext & \texttt{b08601e04326c79dfdd32d625aee71d232d685c3}\\
EleutherAI/lambada\_openai & \texttt{900124bf3b8235c6daf21033af9948b3f07346c4}\\
Reliquary public-noise source & \texttt{6613b9efd72663bd6fbe77f19334ff0725bcb2f2}\\
vLLM sampling source & \texttt{339017c3ed682fd04e59423b09b1efb171b14f24}\\
\bottomrule\end{tabular}\caption{Model, dataset and sampler revisions. For all real inputs we sample from the full vocabulary at temperature one. We apply neither top-$k$ nor top-$p$ truncation.}\label{tab:asset-pins}\end{table*}

\begin{table*}[t]
\centering\small
\caption{\textbf{How fast is FGS relative to each alternative?} Compare methods within each block. GS and the vLLM-derived sampler use different documents, random draws and outputs. Each latency is a geometric mean in $\mu$s per batch for FP32 logits from a BF16 projection. At $B=128$, divide the time in each row by the FGS time in that block. A ratio above one favors FGS. Direct approximation can change the selected token.}
\label{tab:speed}
\setlength{\tabcolsep}{3.0pt}
\renewcommand{\arraystretch}{1.05}
\begin{tabular*}{\linewidth}{@{\extracolsep{\fill}}lrrrrrrrr@{}}
\toprule
& \multicolumn{4}{c}{NVIDIA H100} &\multicolumn{4}{c}{NVIDIA L4}\\
\cmidrule(lr){2-5}\cmidrule(l){6-9}
Implementation & $B=1$ & $B=16$ & $B=128$ & Ratio & $B=1$ & $B=16$ & $B=128$ & Ratio\\
\midrule
\multicolumn{9}{@{}l}{\itshape Gumbel Substitution (token and score)}\\
Original fused interface & 6.08 & 21.50 & 137.76 & $1.513\times$ & 7.91 & 49.00 & 525.13 & $1.003\times$\\
Tuned full evaluation & 6.05 & 21.47 & 137.76 & $1.513\times$ & 7.91 & 48.93 & 525.64 & $1.004\times$\\
\rowcolor{FGSBlue!7}\textbf{FGS} & 5.47 & 15.27 & 91.05 & --- & 7.55 & 45.00 & 523.60 & ---\\
\midrule
\multicolumn{9}{@{}l}{\itshape vLLM-derived sampler (token only)}\\
Matched full evaluation & 3.66 & 11.80 & 72.29 & $1.202\times$ & 4.36 & 28.49 & 310.97 & $1.012\times$\\
Unclamped \texttt{log1p} & 3.67 & 11.44 & 69.87 & $1.162\times$ & 4.30 & 28.38 & 310.88 & $1.012\times$\\
Exponential race, reference & 3.92 & 12.30 & 76.65 & $1.275\times$ & 4.75 & 30.55 & 385.27 & $1.254\times$\\
Exponential race, library & 4.10 & 12.45 & 76.78 & $1.277\times$ & 4.79 & 30.74 & 399.34 & $1.300\times$\\
Direct approximation & 3.24 & 8.19 & 40.71 & $0.677\times$ & 3.72 & 17.75 & 305.01 & $0.993\times$\\
Polynomial filter & 3.79 & 10.97 & 64.38 & $1.071\times$ & 4.47 & 26.52 & 316.74 & $1.031\times$\\
\rowcolor{FGSBlue!7}\textbf{FGS} & 3.84 & 10.33 & 60.13 & --- & 4.55 & 24.91 & 307.28 & ---\\
\bottomrule
\end{tabular*}
\end{table*}

\subsection{Baseline selection and timing}

\paragraph{Separating the effect of filtering from kernel tuning.}
Tile width determines how many tokens the GPU searches together. We tune the GS kernel that scores every token (the \emph{dense} kernel) and \FGS{} independently. For each batch size $B$ and GPU we test widths $\{1{,}024,4{,}096,16{,}384\}$ on synthetic logits with standard deviations 1 and 4. We choose the width with the lowest mean log latency. We fix the choices in Table~\ref{tab:frozen-configs} before testing real inputs and retain them as baselines in Appendix~\ref{app:budget}.

For the vLLM-derived kernels, the \emph{matched source} baseline tests whether filtering saves time when the reference arithmetic stays fixed. It scores every token with the reference transform and shares the fusion setting of \FGS{}. The \emph{tuned direct} baseline tests whether the gain persists when we allow alternative arithmetic. We choose the fastest of modes 0, 6, 9 and 10 on synthetic development inputs. We report direct approximation (mode 13) separately. The mode numbers in Table~\ref{tab:frozen-configs} identify the implementations below.
\begin{itemize}
\item \textbf{Full evaluation.} Mode 0 uses the reference. For draw $u$, mode 6 computes $\log(1-u)$ by calling the CUDA math library's \texttt{log1p} at $-u$. Modes 9 and 10 compare exponential arrival times using the reference and library transforms, respectively. Changes in arithmetic can change the winner for a fixed draw.
\item \textbf{Filtering.} Mode 11 adds a rounding margin to the basic bound. Mode 12 first tightens that bound by subtracting $u/2$. We select between the two on development inputs. An earlier filter (mode 7) uses the reference degree-eight polynomial over the entire input range. For $u<1/4$ this already gives the reference score. For $u\ge1/4$ the filter may need a full evaluation.
\item \textbf{Direct approximation.} Mode 13 ranks approximate scores without checking the winner with the reference arithmetic. It changes the arithmetic and may also change the tile width, so the timing difference cannot isolate the cost of checking.
\end{itemize}

\begin{table*}[t]\centering\small\begin{tabular}{lrrrrrrr}\toprule
 & & \multicolumn{2}{c}{GS tile width} & \multicolumn{4}{c}{vLLM-derived configuration}\\
GPU & $B$ & Source & \textbf{FGS} & \textbf{FGS} & Matched source & Tuned direct & Approximate\\\midrule
L4 & 1 & 1024 & 1024 & 12/0/1024 & 0/0/1024 & 0/1/1024 & 13/1/1024\\
L4 & 8 & -- & -- & 11/1/1024 & 0/1/1024 & 6/1/1024 & 13/1/4096\\
L4 & 16 & 1024 & 1024 & 11/1/4096 & 0/1/4096 & 6/1/4096 & 13/1/16384\\
L4 & 32 & -- & -- & 12/0/4096 & 0/0/4096 & 0/1/4096 & 13/1/16384\\
L4 & 64 & -- & -- & 11/1/4096 & 0/1/4096 & 0/1/4096 & 13/1/4096\\
L4 & 128 & 1024 & 4096 & 12/1/1024 & 0/1/4096 & 6/0/4096 & 13/1/4096\\
H100 & 1 & 1024 & 1024 & 12/1/1024 & 0/1/1024 & 0/1/1024 & 13/0/1024\\
H100 & 8 & -- & -- & 12/1/1024 & 0/1/1024 & 6/1/1024 & 13/1/1024\\
H100 & 16 & 1024 & 1024 & 12/1/1024 & 0/1/1024 & 6/1/1024 & 13/1/1024\\
H100 & 32 & -- & -- & 12/1/1024 & 0/1/1024 & 6/1/1024 & 13/1/4096\\
H100 & 64 & -- & -- & 12/1/1024 & 0/1/1024 & 6/1/1024 & 13/1/16384\\
H100 & 128 & 1024 & 1024 & 12/1/1024 & 0/1/1024 & 6/1/1024 & 13/1/4096\\
\bottomrule\end{tabular}\caption{Settings selected on synthetic logits. Each vLLM-derived triple gives the mode, fusion flag (0 off, 1 on) and tile width. The matched source uses the same flag as \FGS{}. The tuned direct baseline may use a different flag or formula.}\label{tab:frozen-configs}\end{table*}

Table~\ref{tab:speed} compares the direct methods and the polynomial filter at each batch size. We use each method's best development width and fusion setting, subject to the shared flag for the matched source.

In modes 9 and 10, the inner transform gives an exponential draw $E_i$. Each tile maximizes $\exp(z_i-\max_j z_j)/E_i$. Taking the logarithm gives $z_i-\log E_i-\max_j z_j$ in real arithmetic. For fixed draws, the last term is constant within the tile, so the local ranking is unchanged. Since tiles subtract different maxima, each recomputes its winner's log score before comparing winners across tiles. Mode 9 uses the reference transform for $E_i$. Mode 10 caps the draw at $1-2^{-24}$ before calling the library function. Mode 6 leaves the draw uncapped.

\paragraph{What the timer includes.}
We time the GPU work from logits to a winner, including random draws, scoring, any refinements and fallback, and the final comparison across tiles. We preallocate buffers and record 40 calls in a CUDA graph for replay. We separately record the original GS interface, which allocates its own buffers. Replaying the graph excludes Python allocation overhead.

A second benchmark starts from hidden states. It times the output projection, a copy into the FP32 sampler buffer with BF16 conversion where needed, and sampling. The projection runs separately from sampling. Each graph contains 20 calls for GS or 12 for the vLLM-derived kernels. Both benchmarks exclude the rest of the decoder.

\paragraph{Paired comparisons.}
Within a \emph{paired group}, all methods receive the same rows and random keys. We randomize method order in each of seven rounds and take each method's median latency per call. Dividing the baseline median by the \FGS{} median gives the speedup. Values above one favor \FGS{}. We take geometric means of these ratios within tasks, then across the four tasks with equal weight. For time saved in microseconds, we instead average the paired differences between medians, subtracting \FGS{} time from baseline time.

For sampling alone at $B=1$, we take the last state of each document. For $1<B<128$ we partition the 128 rows into contiguous batches. At $B=128$ we reuse all rows with four keys per row. GS has 16, 8 and 4 groups per task at batch sizes 1, 16 and 128, respectively. The vLLM-derived study has 16, 16, 8, 4, 2 and 4 groups per task at batch sizes 1, 8, 16, 32, 64 and 128, respectively.

For group $j$, numbered from zero, GS uses draw index $50+j$ and the vLLM-derived sampler uses seed $2026121441+101j$. When timing projection and sampling together, we use only the first $B$ rows of each task. We use GS draw index 911 or vLLM-derived seed 20261214.

To compute 95\% bootstrap confidence intervals, we resample whole groups so the methods stay paired. With at most four groups we enumerate all ordered resamples. Otherwise we draw 200,000 resamples with a fixed seed. The intervals describe variation within one timing session and have no correction for multiple comparisons. Combined timings have only one group per task, so we report point estimates alone.

\subsection{Public-noise replay and GS timing}

\paragraph{Reconstructing the public keys.}
The public key lets GS regenerate the same noise for each token under both heads. It depends on the row $r$ (numbered from zero within the batch) and draw index $d$. Start with the ASCII prefix \texttt{discover-reliquary-replay-v1}. Append the length-prefixed string \texttt{20261214-frozen}, then $r$ (8 bytes), the length-prefixed string \texttt{paired-real-logits}, $d$ (4 bytes) and four zero bytes. All integers, including the two-byte string lengths, use big-endian order (most significant byte first).

Hash the concatenated bytes with SHA-256. Read the first eight bytes of the digest as a big-endian unsigned integer. Divide by $2^{64}$ in double precision (binary64), then multiply by $2^{64}$ before taking the integer modulo $2^{64}$. These steps preserve the rounding used to generate the original key.

\paragraph{Preserving disagreements.}
With the noise fixed, a change of projection precision can change the GS winner. We compare heads $p$ and $q$ on 512 states with 16 shared draws per state ($d=0,\ldots,15$). The reference chooses different tokens in 85 of 8,192 pairs, spanning 75 states. For the 0.5B model, WikiText-2 and LAMBADA contribute 13 and 24 disagreements, respectively. For the 1.5B model, the counts are 16 and 32.

Different winners could still tie under head $p$. To check, we rescore the token proposed by $q$ using the logits of $p$ and the same noise. We subtract this score from the maximum under $p$. All 85 gaps are positive, so head $p$ strictly prefers its own winner in every disagreement. The largest gap is 0.097876.

The replay test requires \FGS{} to reproduce each head's own result, including disagreements. On each GPU, \FGS{} matches both token indices, both winning score bit patterns, the agreement flag and every bit of the gap for all 8,192 pairs. We report the 16,384 individual decisions per device because the GPUs reuse the same keys (Table~\ref{tab:mechanism-work}).

\paragraph{Why align the draws?}
To isolate the effect of pairing, we kept the same token records. For each prefix we paired every $p$ draw with all 15 differently keyed $q$ draws. Disagreements rose from 1.04\% with shared keys to 70.19\% (86,255 of 122,880 comparisons). With different keys, the comparison also reflects changes in noise. Both samplers reproduce these counts. Reusing each draw in multiple pairs makes the comparisons dependent.

\begin{table*}[t]
\centering\small
\begin{tabular}{lrrrrr}
\toprule
GPU & Tile width & Tiles processed & Full scores per tile & Full fallbacks & Output mismatches\\
\midrule
L4 & 4,096 & 622,592 & 1.072921 & 0 & 0 / 16,384\\
H100 & 1,024 & 2,441,216 & 1.094810 & 2 & 0 / 16,384\\
\bottomrule
\end{tabular}
\caption{\textbf{How much work does replay require?} We count full score evaluations per tile for both GS projections. A fallback counts the checks already made plus evaluation of the entire tile. A mismatch means that the token or any bit of its winning score differs from GS. The devices reuse states and keys. The means describe the guarded GPU calculation with finite draws, whereas Theorem~\ref{thm:main-work} bounds the ideal search.}
\label{tab:mechanism-work}
\end{table*}

\begin{figure*}[t]
\centering
\includegraphics[width=0.93\textwidth]{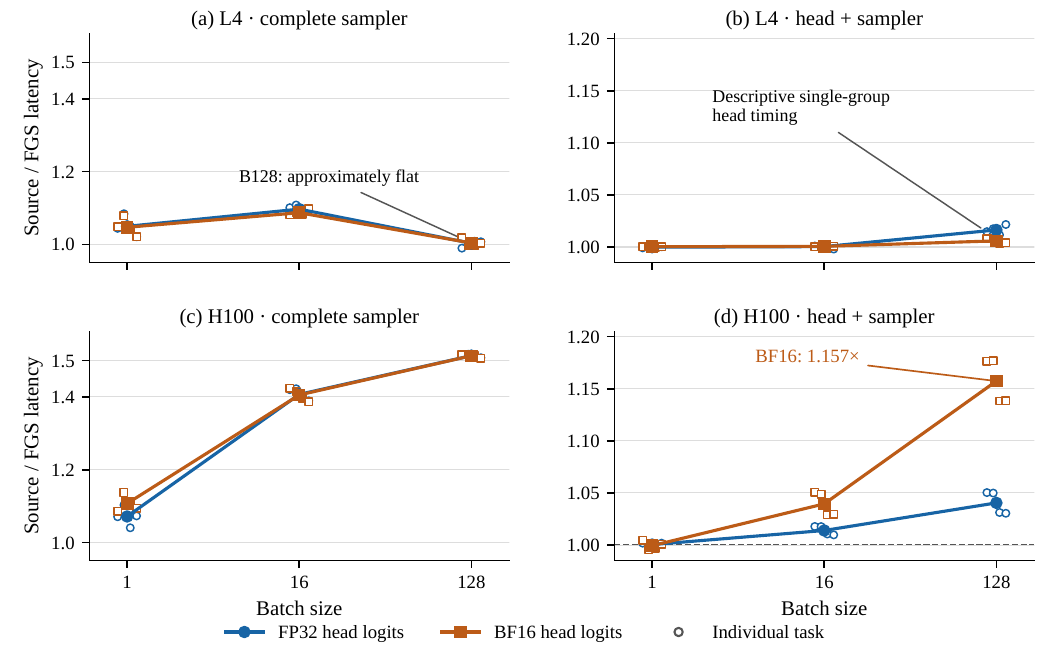}
\caption{GS speedup over independently tuned full evaluation. Hollow markers show individual tasks. FP32 and BF16 identify the projection precision. Both heads supply FP32 logits. The right panels include projection and the copy to the sampler buffer, using one group per task.}
\label{fig:gs-complete}
\end{figure*}

\paragraph{Including the cost of computing logits.}
How much of the time saved by \FGS{} remains when the timer starts before the output projection? Table~\ref{tab:gs-main} and Figure~\ref{fig:gs-complete} compare \FGS{} with tuned dense GS. Tables~\ref{tab:gs-strata-l4} and~\ref{tab:gs-strata-h100} also show the original GS interface.

At $B=128$ on H100, \FGS{} saves a mean of $46.73\,\mu$s per batch for head $p$ and $46.72\,\mu$s for head $q$ in sampling alone. Including projection gives similar savings of $45.35$ and $45.97\,\mu$s, respectively. On L4, sampling alone saves $1.64\,\mu$s for $p$ and $1.99\,\mu$s for $q$. Including projection raises these figures to $129.51$ and $14.91\,\mu$s, respectively. The combined measurements use fewer groups, different keys and shorter graphs. We cannot attribute the larger L4 differences to sampling alone.

\begin{table}[t]
\centering
\small
\setlength{\tabcolsep}{3.2pt}
\begin{tabular}{lrcccc}
\toprule
 & & \multicolumn{2}{c}{Sampler} & \multicolumn{2}{c}{Projection + sampler}\\
GPU & $B$ & FP32 & BF16 & FP32 & BF16\\
\midrule
L4 & 1 & 1.050 & 1.047 & 1.000 & 1.000\\
L4 & 16 & 1.097 & 1.087 & 1.000 & 1.001\\
L4 & 128 & 1.003 & 1.004 & 1.016 & 1.006\\
H100 & 1 & 1.072 & 1.107 & 1.000 & 0.999\\
H100 & 16 & 1.407 & 1.405 & 1.014 & 1.040\\
H100 & 128 & 1.513 & 1.513 & 1.040 & 1.157\\
\bottomrule
\end{tabular}
\caption{\textbf{How much of the GS speedup remains when we include the output projection?} Each entry divides the time for tuned full evaluation by the time for FGS, then takes the geometric mean across the four tasks. FP32 and BF16 describe the projection. Both samplers receive FP32 logits. The combined timings use only one group per task, so the difference at $B=128$ on L4 cannot be attributed to sampling alone.}
\label{tab:gs-main}
\end{table}

\begin{table*}[t]\centering\small\setlength{\tabcolsep}{4pt}
\begin{tabular}{rllrrrr}\toprule
$B$ & Head & Task & Tuned source / \textbf{FGS} & Original API / \textbf{FGS} & Head ratio & Head $\Delta\,\mu$s\\\midrule
1 & FP32 & 0.5B / LAMBADA & 1.044 [1.003, 1.082] & 1.043 [1.002, 1.081] & 0.999 & -1.69\\
1 & FP32 & 0.5B / WikiText & 1.084 [1.063, 1.104] & 1.086 [1.064, 1.107] & 1.000 & 0.18\\
1 & FP32 & 1.5B / LAMBADA & 1.050 [1.024, 1.076] & 1.050 [1.024, 1.077] & 1.000 & -0.61\\
1 & FP32 & 1.5B / WikiText & 1.021 [0.995, 1.047] & 1.021 [0.995, 1.046] & 1.000 & 0.87\\
1 & BF16 & 0.5B / LAMBADA & 1.049 [1.009, 1.085] & 1.050 [1.009, 1.086] & 1.000 & 0.51\\
1 & BF16 & 0.5B / WikiText & 1.079 [1.058, 1.101] & 1.079 [1.058, 1.100] & 1.001 & 0.92\\
1 & BF16 & 1.5B / LAMBADA & 1.040 [1.015, 1.066] & 1.041 [1.016, 1.068] & 1.000 & -0.46\\
1 & BF16 & 1.5B / WikiText & 1.021 [0.993, 1.049] & 1.019 [0.990, 1.048] & 1.000 & 0.31\\
\midrule
16 & FP32 & 0.5B / LAMBADA & 1.101 [1.077, 1.123] & 1.098 [1.075, 1.119] & 1.001 & 2.41\\
16 & FP32 & 0.5B / WikiText & 1.108 [1.088, 1.124] & 1.102 [1.080, 1.121] & 1.001 & 3.33\\
16 & FP32 & 1.5B / LAMBADA & 1.086 [1.065, 1.105] & 1.086 [1.065, 1.106] & 1.001 & 5.53\\
16 & FP32 & 1.5B / WikiText & 1.093 [1.067, 1.116] & 1.093 [1.068, 1.112] & 0.998 & -8.50\\
16 & BF16 & 0.5B / LAMBADA & 1.081 [1.047, 1.120] & 1.080 [1.047, 1.117] & 1.000 & 0.51\\
16 & BF16 & 0.5B / WikiText & 1.086 [1.064, 1.107] & 1.086 [1.063, 1.107] & 1.001 & 0.72\\
16 & BF16 & 1.5B / LAMBADA & 1.083 [1.050, 1.119] & 1.075 [1.046, 1.103] & 1.001 & 1.64\\
16 & BF16 & 1.5B / WikiText & 1.098 [1.067, 1.133] & 1.114 [1.090, 1.140] & 1.001 & 1.43\\
\midrule
128 & FP32 & 0.5B / LAMBADA & 0.990 [0.977, 1.001] & 0.979 [0.971, 0.986] & 1.015 & 85.66\\
128 & FP32 & 0.5B / WikiText & 1.007 [0.989, 1.043] & 1.008 [0.981, 1.047] & 1.018 & 100.51\\
128 & FP32 & 1.5B / LAMBADA & 1.009 [0.984, 1.036] & 1.011 [0.989, 1.034] & 1.012 & 116.38\\
128 & FP32 & 1.5B / WikiText & 1.007 [0.983, 1.049] & 0.988 [0.975, 1.002] & 1.022 & 215.50\\
128 & BF16 & 0.5B / LAMBADA & 1.018 [1.007, 1.029] & 1.005 [0.996, 1.013] & 1.008 & 18.12\\
128 & BF16 & 0.5B / WikiText & 0.997 [0.985, 1.014] & 0.999 [0.988, 1.010] & 1.008 & 17.25\\
128 & BF16 & 1.5B / LAMBADA & 0.997 [0.975, 1.030] & 1.005 [0.989, 1.025] & 1.004 & 11.42\\
128 & BF16 & 1.5B / WikiText & 1.004 [0.980, 1.025] & 1.002 [0.983, 1.018] & 1.004 & 12.85\\
\bottomrule\end{tabular}
\caption{GS on L4 by task. Brackets give 95\% paired bootstrap confidence intervals for sampling alone. The last two columns compare projection and sampling together against tuned dense GS, using one group per task. A ratio below one or negative time saved means \FGS{} was slower.}
\label{tab:gs-strata-l4}\end{table*}
\begin{table*}[t]\centering\small\setlength{\tabcolsep}{4pt}
\begin{tabular}{rllrrrr}\toprule
$B$ & Head & Task & Tuned source / \textbf{FGS} & Original API / \textbf{FGS} & Head ratio & Head $\Delta\,\mu$s\\\midrule
1 & FP32 & 0.5B / LAMBADA & 1.071 [1.021, 1.119] & 1.080 [1.028, 1.132] & 1.002 & 0.35\\
1 & FP32 & 0.5B / WikiText & 1.103 [1.070, 1.140] & 1.129 [1.099, 1.160] & 0.999 & -0.11\\
1 & FP32 & 1.5B / LAMBADA & 1.040 [1.014, 1.068] & 1.079 [1.052, 1.109] & 0.999 & -0.40\\
1 & FP32 & 1.5B / WikiText & 1.073 [1.033, 1.114] & 1.073 [1.033, 1.113] & 1.002 & 0.57\\
1 & BF16 & 0.5B / LAMBADA & 1.086 [1.035, 1.133] & 1.087 [1.038, 1.132] & 1.005 & 0.48\\
1 & BF16 & 0.5B / WikiText & 1.137 [1.109, 1.167] & 1.149 [1.119, 1.181] & 0.996 & -0.48\\
1 & BF16 & 1.5B / LAMBADA & 1.112 [1.086, 1.143] & 1.117 [1.090, 1.147] & 0.997 & -0.55\\
1 & BF16 & 1.5B / WikiText & 1.094 [1.051, 1.138] & 1.093 [1.050, 1.137] & 1.001 & 0.13\\
\midrule
16 & FP32 & 0.5B / LAMBADA & 1.420 [1.411, 1.431] & 1.423 [1.414, 1.434] & 1.018 & 6.38\\
16 & FP32 & 0.5B / WikiText & 1.422 [1.409, 1.435] & 1.424 [1.410, 1.437] & 1.018 & 6.30\\
16 & FP32 & 1.5B / LAMBADA & 1.396 [1.378, 1.414] & 1.398 [1.380, 1.415] & 1.011 & 6.09\\
16 & FP32 & 1.5B / WikiText & 1.389 [1.365, 1.406] & 1.392 [1.368, 1.408] & 1.010 & 5.60\\
16 & BF16 & 0.5B / LAMBADA & 1.423 [1.413, 1.434] & 1.427 [1.417, 1.438] & 1.051 & 6.48\\
16 & BF16 & 0.5B / WikiText & 1.415 [1.401, 1.427] & 1.416 [1.403, 1.429] & 1.049 & 6.34\\
16 & BF16 & 1.5B / LAMBADA & 1.397 [1.380, 1.412] & 1.398 [1.382, 1.414] & 1.029 & 5.80\\
16 & BF16 & 1.5B / WikiText & 1.387 [1.365, 1.403] & 1.389 [1.367, 1.405] & 1.030 & 5.88\\
\midrule
128 & FP32 & 0.5B / LAMBADA & 1.516 [1.508, 1.521] & 1.516 [1.508, 1.520] & 1.050 & 46.33\\
128 & FP32 & 0.5B / WikiText & 1.517 [1.515, 1.519] & 1.518 [1.517, 1.519] & 1.050 & 46.27\\
128 & FP32 & 1.5B / LAMBADA & 1.513 [1.509, 1.516] & 1.513 [1.510, 1.517] & 1.031 & 44.94\\
128 & FP32 & 1.5B / WikiText & 1.508 [1.505, 1.510] & 1.508 [1.505, 1.510] & 1.030 & 43.85\\
128 & BF16 & 0.5B / LAMBADA & 1.515 [1.508, 1.520] & 1.515 [1.507, 1.519] & 1.176 & 46.03\\
128 & BF16 & 0.5B / WikiText & 1.517 [1.514, 1.520] & 1.517 [1.513, 1.520] & 1.177 & 46.32\\
128 & BF16 & 1.5B / LAMBADA & 1.513 [1.510, 1.517] & 1.513 [1.509, 1.517] & 1.138 & 45.70\\
128 & BF16 & 1.5B / WikiText & 1.507 [1.504, 1.510] & 1.507 [1.504, 1.510] & 1.139 & 45.83\\
\bottomrule\end{tabular}
\caption{GS on H100 by task. Brackets give 95\% paired bootstrap confidence intervals for sampling alone. The last two columns compare projection and sampling together against tuned dense GS, using one group per task. A ratio below one or negative time saved means \FGS{} was slower.}
\label{tab:gs-strata-h100}\end{table*}

\subsection{Refinement budget and tile width}\label{app:budget}

\paragraph{Predicting the cost of a smaller budget.}
Theorem~\ref{thm:main-work} bounds the mean number of full evaluations and the chance of exceeding a budget under continuous randomness. On the GPU, each fallback repeats the entire tile. To measure how often a smaller budget forces that extra work, we repeated the GS timings at $B=128$. At each of the three tile widths we allowed $m\in\{1,2,4,8,16\}$ refinements.

We held the original timing draw indices 50--53 fixed across implementations. These differ from the indices used to replay the two heads above. On each GPU, checksums of all eight logit matrices matched those in its original timing session. Each group in the new session interleaves 15 filtered and three dense configurations. We read the work counters outside the timed graph and count each input once.

No tile on these real inputs required fallback at budget 16. We can therefore use each tile's count $k$ at that budget to predict the work at a smaller budget $m$. If $k\le m$, the search finishes in $k$ evaluations. Otherwise, after $m$ attempts, fallback evaluates all $M$ positions in the tile, including repeats and padding, for a total of $m+M$. The prediction matched all 6,455,296 comparisons across smaller budgets, heads, widths and devices. On other inputs, a zero or nonfinite maximum can also trigger fallback.

\paragraph{Why the reference width matters.}
A filter can beat full evaluation at the same tile width and still lose to a well-tuned dense kernel. At $m=8$, Table~\ref{tab:budget-work} compares both baselines. Matching widths isolates the change in work inside each tile. Tuning the dense width independently shows whether filtering improves on the best dense setting selected on development inputs.

On H100 at width 16,384, filtering gives a $2.537\times$ speedup over dense evaluation at that width. Yet the filter takes over three times as long as the tuned dense kernel. At width 16,384 some intermediate values no longer fit in the GPU's fast storage locations, called registers. The compiler reports such \emph{register spills} for every tile kernel at this width and none at the two smaller widths. Isolating the cost of spills would require hardware profiling.

\begin{table*}[t]
\centering\small
\setlength{\tabcolsep}{5pt}
\begin{tabular}{rrrrrrrrrr}
\toprule
 & & & & \multicolumn{3}{c}{H100} & \multicolumn{3}{c}{L4}\\
\cmidrule(lr){5-7}\cmidrule(lr){8-10}
$M$ & Tiles & Calls/tile & Calls/row & $\mu$s & Same $M$ & Tuned & $\mu$s & Same $M$ & Tuned\\
\midrule
1,024 & 305,152 & 1.0936 & 162.95 & 91.77 & 1.513 & 1.513 & 451.94 & 1.012 & 1.012 \\
4,096 & 77,824 & 1.0718 & 40.73 & 93.63 & 2.710 & 1.483 & 429.76 & 2.051 & 1.064 \\
16,384 & 20,480 & 1.0644 & 10.64 & 445.96 & 2.537 & 0.311 & 1,077.39 & 3.087 & 0.425 \\
\bottomrule
\end{tabular}
\caption{GS with a BF16 projection at $B=128$ and $m=8$. Calls count full score evaluations. At each width both GPUs did the same total work over 2,048 decisions, with no fallback. Times measure \FGS{} sampling per batch. Speedups compare against dense GS at the same width (Same $M$) or at the independently selected width of 1,024 (Tuned).}
\label{tab:budget-work}
\end{table*}

\paragraph{Variation across runs.}
At the original widths and budget $m=8$, the work counts matched the earlier measurements in every group. Speedups varied even with those counts fixed, so we report the sessions separately. With the BF16 head, \FGS{} achieved $1.513\times$ on H100 in both sessions. On L4 the speedup changed from $1.004\times$ to $1.064\times$. In the new session \FGS{} beat tuned dense GS in 13 of 16 groups on L4 and all 16 on H100. With the FP32 head, the new session gave $1.513\times$ on H100 and $1.042\times$ on L4.

\paragraph{Checking local as well as final decisions.}
A higher score elsewhere in the row can hide an incorrect tile winner. We therefore compare each filtered tile against dense evaluation at the same width and each final output against the original GS interface. Across both GPUs, token indices and FP32 score bits matched in all 8,069,120 tile comparisons and all 122,880 final comparisons. The final comparisons cover 15 configurations on the same 2,048 rows per head and device. They are separate from the 122,880 comparisons across keys above. A separate CPU implementation also matched all tokens and score bits on a fixed subset of 128 outputs per device.

To check the arithmetic used in this session, we repeated the finite-domain test in Appendix~\ref{app:finite-contract} on both devices. For all 36 compiled configurations we checked stored kernel hashes and instruction patterns for the logarithms, rounding margins and floating-point operations. Five configurations also appeared in the earlier study. Their GPU intermediate assembly (PTX) and executable code sections matched the earlier versions. Only debug line information differed in the binaries. For the additional configurations, matching instruction patterns does not establish that every compiled arithmetic operation is equivalent.

\paragraph{Exposing rare fallback on controlled inputs.}
Real model outputs need not contain the configuration that maximizes the expected work in Theorem~\ref{thm:main-work}. We therefore set $n$ logits to zero in each tile of width 1,024 and mask all other positions. We test each $n\in\{2,3,5,9,17\}$ at all five budgets. Each configuration uses 512 rows of 512 tiles and the same keys (draw index 810). The GPUs produced identical histograms of evaluations per tile for all 25 configurations. These tests measure work and agreement only. We did not time them.

Three equal active logits maximize the ideal mean number of evaluations with no budget limit. A budget of eight lets the search check all three if needed. We observe 1.29633 full evaluations per tile on each GPU, close to the ideal mean (1.29700 rounded).

To make fallback possible, Table~\ref{tab:budget-control} uses one more active token than the budget allows ($n=m+1$). In the ideal model fallback then occurs exactly when the unrestricted search would check every active token. We compute this probability in~\eqref{eq:app-equal-fallback} by polynomial expansion and check it independently by numerical quadrature. Multiplying the probability by the number of tiles gives the expected fallback count.

\begin{table}[t]
\centering\small
\setlength{\tabcolsep}{3.2pt}
\begin{tabular}{rrrrrr}
\toprule
 & & \multicolumn{2}{c}{Fallbacks} & \multicolumn{2}{c}{Mean work $W$}\\
\cmidrule(lr){3-4}\cmidrule(lr){5-6}
$n$ & $m$ & Expected & GPU & Ideal & GPU \\
\midrule
2 & 1 & 69,269.22 & 69,261 & 271.5829 & 271.5508 \\
3 & 2 & 23,519.67 & 23,431 & 93.0810 & 92.7343 \\
5 & 4 & 3,008.24 & 2,969 & 12.9666 & 12.8125 \\
9 & 8 & 53.24 & 51 & 1.3324 & 1.3233 \\
17 & 16 & 0.0175 & 1 & 1.0626 & 1.0675 \\
\bottomrule
\end{tabular}
\caption{Fallback counts and mean full evaluations per tile ($W$) for $n=m+1$ equal active logits. Each row covers 262,144 tiles per device. Predictions use independent continuous uniform draws. GPU measurements use finite draws and a rounding margin.}
\label{tab:budget-control}
\end{table}

At $n=17$ the expected count is only 0.0175, yet each GPU recorded one fallback. To see how this can happen, we replayed the same random bits on the CPU using the basic bound without a margin. In one tile the highest score was about $-0.00039$, while even the smallest active bound was $+0.01886$. After 16 checks the remaining token could still win according to its bound. The GPU records only aggregate histograms, so we cannot tell whether it fell back on this particular tile.

\subsection{Comparisons in the vLLM-derived kernels}\label{app:second}

\paragraph{Can the largest bound choose the token?}
The basic bound omits the inner logarithm. Selecting the largest bound directly can therefore change a token's probability of winning. With logits $(0,\log 2)$, Gumbel-Max selects token 1 with probability $2/3$ under independent continuous uniform draws. Ranking by $z_i-\log U_i$ instead selects token 1 when $U_1<2U_0$, up to ties of probability zero. Given $U_0=u$, the chance of this event is $\min(2u,1)$. Averaging gives $\int_0^1\min(2u,1)\,du=3/4$.

We tested the same logits on 1,024 rows per seed, using seeds 17, 29, 43, 59, 79, 101, 127 and 163. Of 8,192 draws, token 1 won 6,148 times under the basic bound alone and 5,467 times under the reference. Refining candidates with either bound removed all 681 discrepancies. Counts agreed on both devices with fusion on and off.

\begin{table}[t]
\centering\small
\caption{\textbf{What does a full score check buy?} On H100, the first two columns of results measure work per tile and time per batch for the vLLM-derived sampler on model outputs ($B=16$, $M=1{,}024$). The last column counts choices that differ from the reference on 2,048 constructed near ties ($M=32$). All methods allow fused multiply-add instructions.}
\label{tab:precision}
\setlength{\tabcolsep}{2.5pt}
\begin{tabular*}{\linewidth}{@{\extracolsep{\fill}}lrrr@{}}
\toprule
Method & \shortstack[r]{Full scores\\per tile} & \shortstack[r]{Latency\\($\mu$s)} & \shortstack[r]{Changed\\tokens}\\
\midrule
Reference & 1,024 & 11.798 & --- \\
FGS, basic bound & 1.094 & 10.733 & 0 \\
FGS, tighter bound & 1.023 & 10.326 & 0 \\
Direct approximation & 0 & 8.194 & 1,233\\
\bottomrule
\end{tabular*}
\par\vspace{3pt}
\begin{minipage}{\linewidth}\footnotesize
Zero full scores means that every score uses approximate arithmetic. All methods select the same tokens on the 512 model inputs.
\end{minipage}
\end{table}

\paragraph{When do approximate scores change the decision?}
Mode 13 keeps both stages of the transform and ranks tokens using approximate logarithms. On real logits it agreed with the reference, as did modes 6, 7, 9, 10, 11 and 12. Each mode matched all 5,120 replay decisions and all 4,160 timed rows on each GPU at both fusion settings. Replay used seeds 307, 331, 353, 379, 401, 431, 457, 479, 503 and 541. The two checks reuse the same logits.

A small numerical change can reverse the winner when the top two scores nearly tie. To construct such cases, we fix the draws for two tokens and find the second logit that would make their scores equal. We compute this threshold twice, once with each scoring rule. Setting the second logit to the rounded midpoint between the thresholds puts the decision where the rules may disagree. We use seed 2026121407 and tile width 32. The row index gives the counter position in the random number generator.

For example, row zero has logits $(0,-0.5133087635040283)$. The reference selects index 1 and direct approximation selects index 0. On each GPU, mode 13 changed 1,235 of 2,048 decisions with fusion disabled and 1,233 with fusion enabled. Both \FGS{} modes reproduced every decision. We chose these cases to test whether the filter stops too early. They give no estimate of how often such near ties occur on natural text.

\begin{figure*}[t]
\centering\includegraphics[width=0.93\textwidth]{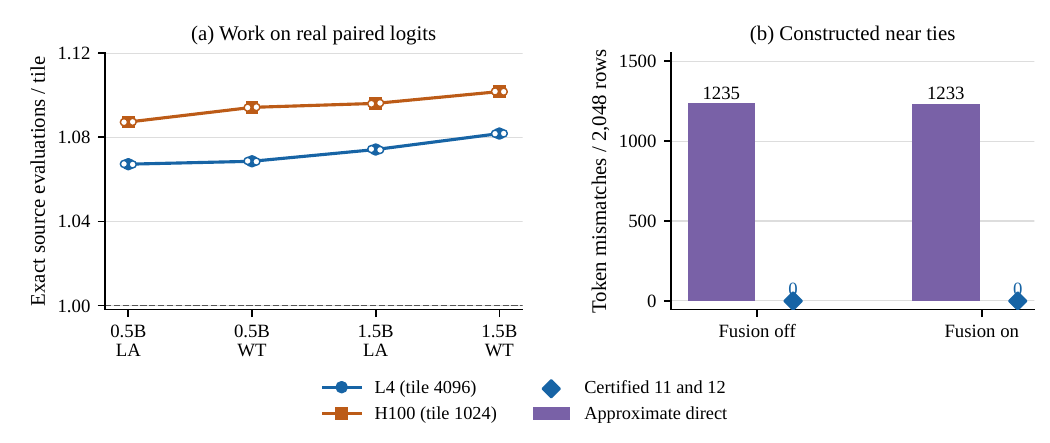}
\caption{Left, full score evaluations per tile in the original GS replay, including fallback. Hollow markers distinguish projection precisions. LA and WT denote LAMBADA and WikiText-2. Right, disagreements with the vLLM-derived reference on 2,048 constructed near ties per fusion setting. Modes 11 and 12 match every token. The two GPUs agree on the counts of changed tokens.}
\label{fig:mechanism-checks}
\end{figure*}

\begin{figure*}[t]
\centering
\includegraphics[width=0.9\textwidth]{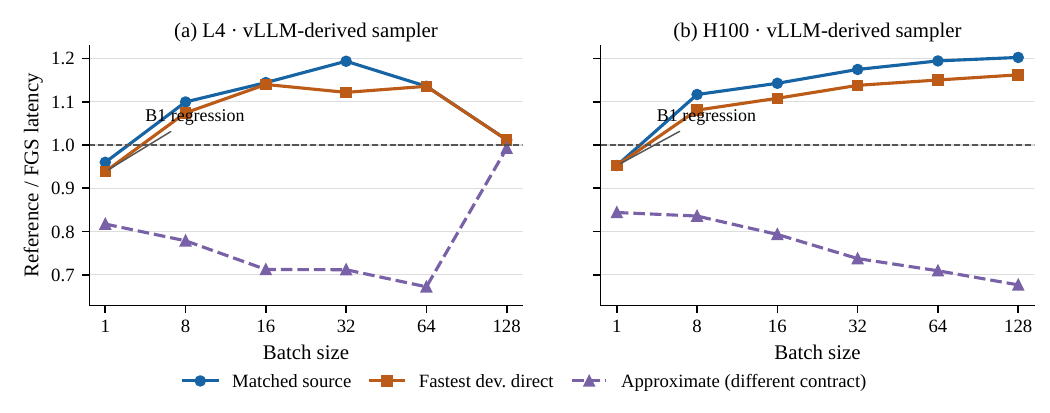}
\caption{Speedups on held-out text for the vLLM-derived sampler. Values above one favor \FGS{}. The matched source shares its fusion setting with \FGS{}. We select the tuned direct baseline independently. Direct approximation can change the chosen token for the same draw.}
\label{fig:vllm-performance}
\end{figure*}

\paragraph{When does filtering lose?}
At $B=1$ both \FGS{} and the polynomial filter take longer than the matched reference on both devices. At $B=128$ on H100, the fastest direct method selected on development inputs takes $69.87\,\mu$s per batch. The polynomial filter reduces this to $64.38\,\mu$s and \FGS{} to $60.13\,\mu$s. Direct approximation is faster than \FGS{} at every tested batch size on both GPUs, but can change the winning token. Figure~\ref{fig:vllm-performance} and Tables~\ref{tab:vllm-strata-l4} and~\ref{tab:vllm-strata-h100} show the comparisons across batch sizes.

\paragraph{Effect of the output projection.}
Including the BF16 projection and conversion to FP32 reduces the relative benefit of faster sampling (Tables~\ref{tab:vllm-head-l4} and~\ref{tab:vllm-head-h100}). At $B=128$ on H100, the four-task geometric mean speedups are $1.046\times$ over mode 0 and $1.037\times$ over mode 6. Both baselines use fusion. On L4 the ratios are close to one. At this batch size the L4 sampler benchmark selected mode 6 with fusion disabled. The combined benchmark measured mode 6 only with fusion enabled, so the two comparisons use different baselines.

\clearpage

\begin{table*}[p]\centering\small\renewcommand{\arraystretch}{0.935}\setlength{\tabcolsep}{5pt}
\begin{tabular}{rlrrr}\toprule
$B$ & Task & Matched source / \textbf{FGS} & Tuned direct / \textbf{FGS} & Approximate / \textbf{FGS}\\\midrule
1 & 0.5B / LAMBADA & 0.971 [0.961, 0.981] & 0.948 [0.937, 0.960] & 0.825 [0.816, 0.836]\\
1 & 0.5B / WikiText & 0.958 [0.943, 0.973] & 0.936 [0.922, 0.949] & 0.817 [0.804, 0.828]\\
1 & 1.5B / LAMBADA & 0.965 [0.950, 0.978] & 0.947 [0.933, 0.961] & 0.822 [0.810, 0.833]\\
1 & 1.5B / WikiText & 0.947 [0.931, 0.962] & 0.924 [0.910, 0.937] & 0.806 [0.793, 0.818]\\
\midrule
8 & 0.5B / LAMBADA & 1.114 [1.103, 1.129] & 1.075 [1.063, 1.086] & 0.789 [0.781, 0.798]\\
8 & 0.5B / WikiText & 1.096 [1.081, 1.108] & 1.077 [1.055, 1.099] & 0.776 [0.764, 0.787]\\
8 & 1.5B / LAMBADA & 1.100 [1.075, 1.125] & 1.067 [1.042, 1.090] & 0.773 [0.758, 0.788]\\
8 & 1.5B / WikiText & 1.088 [1.056, 1.122] & 1.078 [1.049, 1.108] & 0.778 [0.758, 0.798]\\
\midrule
16 & 0.5B / LAMBADA & 1.152 [1.117, 1.187] & 1.149 [1.133, 1.165] & 0.718 [0.700, 0.737]\\
16 & 0.5B / WikiText & 1.163 [1.115, 1.239] & 1.143 [1.118, 1.172] & 0.709 [0.693, 0.730]\\
16 & 1.5B / LAMBADA & 1.126 [1.100, 1.146] & 1.129 [1.099, 1.155] & 0.707 [0.689, 0.719]\\
16 & 1.5B / WikiText & 1.135 [1.128, 1.143] & 1.138 [1.126, 1.152] & 0.716 [0.708, 0.725]\\
\midrule
32 & 0.5B / LAMBADA & 1.194 [1.182, 1.202] & 1.119 [1.110, 1.126] & 0.714 [0.712, 0.716]\\
32 & 0.5B / WikiText & 1.192 [1.183, 1.201] & 1.119 [1.116, 1.123] & 0.709 [0.707, 0.712]\\
32 & 1.5B / LAMBADA & 1.197 [1.194, 1.200] & 1.126 [1.122, 1.131] & 0.714 [0.711, 0.716]\\
32 & 1.5B / WikiText & 1.191 [1.181, 1.197] & 1.122 [1.118, 1.125] & 0.711 [0.709, 0.713]\\
\midrule
64 & 0.5B / LAMBADA & 1.143 [1.140, 1.145] & 1.143 [1.140, 1.145] & 0.672 [0.670, 0.673]\\
64 & 0.5B / WikiText & 1.128 [1.126, 1.130] & 1.128 [1.126, 1.130] & 0.673 [0.672, 0.673]\\
64 & 1.5B / LAMBADA & 1.133 [1.132, 1.135] & 1.133 [1.132, 1.135] & 0.674 [0.672, 0.676]\\
64 & 1.5B / WikiText & 1.138 [1.127, 1.150] & 1.138 [1.127, 1.150] & 0.672 [0.663, 0.681]\\
\midrule
128 & 0.5B / LAMBADA & 1.012 [1.012, 1.013] & 1.012 [1.011, 1.012] & 0.993 [0.991, 0.994]\\
128 & 0.5B / WikiText & 1.011 [1.010, 1.013] & 1.011 [1.009, 1.013] & 0.992 [0.992, 0.993]\\
128 & 1.5B / LAMBADA & 1.012 [1.010, 1.013] & 1.012 [1.011, 1.013] & 0.993 [0.992, 0.993]\\
128 & 1.5B / WikiText & 1.013 [1.012, 1.013] & 1.012 [1.011, 1.013] & 0.993 [0.992, 0.994]\\
\bottomrule\end{tabular}
\caption{L4 sampling latency for each vLLM-derived baseline divided by \FGS{} latency, with 95\% paired bootstrap confidence intervals. Values below one favor the baseline. Direct approximation (mode 13) can change the chosen token for a fixed draw.}
\label{tab:vllm-strata-l4}\end{table*}
\begin{table*}[p]\centering\small\renewcommand{\arraystretch}{0.935}\setlength{\tabcolsep}{5pt}
\begin{tabular}{rlrrr}\toprule
$B$ & Task & Matched source / \textbf{FGS} & Tuned direct / \textbf{FGS} & Approximate / \textbf{FGS}\\\midrule
1 & 0.5B / LAMBADA & 0.961 [0.932, 0.987] & 0.961 [0.932, 0.987] & 0.853 [0.827, 0.875]\\
1 & 0.5B / WikiText & 0.965 [0.938, 0.985] & 0.965 [0.938, 0.985] & 0.845 [0.819, 0.864]\\
1 & 1.5B / LAMBADA & 0.960 [0.948, 0.971] & 0.960 [0.948, 0.971] & 0.853 [0.843, 0.863]\\
1 & 1.5B / WikiText & 0.925 [0.906, 0.941] & 0.925 [0.906, 0.941] & 0.826 [0.808, 0.842]\\
\midrule
8 & 0.5B / LAMBADA & 1.127 [1.123, 1.130] & 1.091 [1.087, 1.094] & 0.843 [0.840, 0.846]\\
8 & 0.5B / WikiText & 1.113 [1.101, 1.123] & 1.079 [1.067, 1.089] & 0.831 [0.823, 0.838]\\
8 & 1.5B / LAMBADA & 1.118 [1.110, 1.124] & 1.080 [1.072, 1.086] & 0.838 [0.832, 0.843]\\
8 & 1.5B / WikiText & 1.109 [1.095, 1.122] & 1.073 [1.060, 1.085] & 0.831 [0.821, 0.840]\\
\midrule
16 & 0.5B / LAMBADA & 1.149 [1.138, 1.158] & 1.115 [1.105, 1.124] & 0.798 [0.791, 0.805]\\
16 & 0.5B / WikiText & 1.144 [1.133, 1.154] & 1.109 [1.098, 1.118] & 0.794 [0.787, 0.801]\\
16 & 1.5B / LAMBADA & 1.146 [1.136, 1.155] & 1.111 [1.101, 1.119] & 0.797 [0.790, 0.803]\\
16 & 1.5B / WikiText & 1.131 [1.121, 1.141] & 1.097 [1.088, 1.107] & 0.785 [0.778, 0.792]\\
\midrule
32 & 0.5B / LAMBADA & 1.182 [1.173, 1.188] & 1.145 [1.135, 1.151] & 0.741 [0.735, 0.745]\\
32 & 0.5B / WikiText & 1.165 [1.164, 1.167] & 1.129 [1.127, 1.130] & 0.733 [0.732, 0.734]\\
32 & 1.5B / LAMBADA & 1.180 [1.178, 1.184] & 1.144 [1.142, 1.147] & 0.742 [0.740, 0.745]\\
32 & 1.5B / WikiText & 1.170 [1.165, 1.181] & 1.133 [1.128, 1.144] & 0.734 [0.731, 0.741]\\
\midrule
64 & 0.5B / LAMBADA & 1.197 [1.196, 1.197] & 1.150 [1.150, 1.151] & 0.709 [0.709, 0.709]\\
64 & 0.5B / WikiText & 1.193 [1.191, 1.195] & 1.149 [1.147, 1.151] & 0.708 [0.708, 0.709]\\
64 & 1.5B / LAMBADA & 1.193 [1.191, 1.195] & 1.149 [1.148, 1.151] & 0.711 [0.711, 0.711]\\
64 & 1.5B / WikiText & 1.194 [1.192, 1.195] & 1.151 [1.149, 1.154] & 0.711 [0.708, 0.714]\\
\midrule
128 & 0.5B / LAMBADA & 1.204 [1.202, 1.206] & 1.163 [1.161, 1.166] & 0.678 [0.677, 0.679]\\
128 & 0.5B / WikiText & 1.202 [1.201, 1.204] & 1.162 [1.161, 1.164] & 0.677 [0.676, 0.679]\\
128 & 1.5B / LAMBADA & 1.203 [1.202, 1.204] & 1.162 [1.161, 1.164] & 0.677 [0.676, 0.678]\\
128 & 1.5B / WikiText & 1.200 [1.199, 1.201] & 1.160 [1.159, 1.162] & 0.676 [0.675, 0.677]\\
\bottomrule\end{tabular}
\caption{H100 sampling latency for each vLLM-derived baseline divided by \FGS{} latency, with 95\% paired bootstrap confidence intervals. Values below one favor the baseline. Direct approximation (mode 13) can change the chosen token for a fixed draw.}
\label{tab:vllm-strata-h100}\end{table*}
\begin{table*}[p]\centering\small\renewcommand{\arraystretch}{0.935}\begin{tabular}{rlrrrr}\toprule
$B$ & Task & \textbf{FGS} $\mu$s & Source $0/f1$ ratio & Direct $6/f1$ ratio & Approx.\ $13/f1$ ratio\\\midrule
1 & 0.5B / LAMBADA & 1116.67 & 0.999 & 1.000 & 0.999\\
1 & 0.5B / WikiText & 1116.93 & 0.999 & 1.000 & 1.000\\
1 & 1.5B / LAMBADA & 1841.58 & 0.999 & 1.000 & 1.000\\
1 & 1.5B / WikiText & 1840.38 & 1.001 & 1.000 & 1.000\\
\midrule
8 & 0.5B / LAMBADA & 1138.52 & 1.002 & 1.001 & 0.997\\
8 & 0.5B / WikiText & 1138.26 & 1.001 & 1.001 & 0.997\\
8 & 1.5B / LAMBADA & 1925.89 & 1.000 & 1.000 & 0.998\\
8 & 1.5B / WikiText & 1926.31 & 1.000 & 1.000 & 0.999\\
\midrule
16 & 0.5B / LAMBADA & 1197.06 & 1.003 & 1.003 & 0.993\\
16 & 0.5B / WikiText & 1196.03 & 1.003 & 1.003 & 0.994\\
16 & 1.5B / LAMBADA & 1987.58 & 1.003 & 1.002 & 0.996\\
16 & 1.5B / WikiText & 1987.67 & 1.003 & 1.002 & 0.997\\
\midrule
32 & 0.5B / LAMBADA & 1363.97 & 1.004 & 1.004 & 0.990\\
32 & 0.5B / WikiText & 1363.54 & 1.005 & 1.005 & 0.992\\
32 & 1.5B / LAMBADA & 2300.50 & 1.003 & 1.003 & 0.994\\
32 & 1.5B / WikiText & 2304.34 & 1.003 & 1.004 & 0.995\\
\midrule
64 & 0.5B / LAMBADA & 1595.65 & 1.005 & 1.006 & 0.976\\
64 & 0.5B / WikiText & 1592.06 & 1.004 & 1.006 & 0.976\\
64 & 1.5B / LAMBADA & 2485.50 & 1.003 & 1.005 & 0.987\\
64 & 1.5B / WikiText & 2486.27 & 1.003 & 1.007 & 0.984\\
\midrule
128 & 0.5B / LAMBADA & 2072.75 & 1.000 & 0.998 & 0.998\\
128 & 0.5B / WikiText & 2070.87 & 1.000 & 1.001 & 0.997\\
128 & 1.5B / LAMBADA & 2967.81 & 0.998 & 0.997 & 0.996\\
128 & 1.5B / WikiText & 2953.98 & 1.001 & 1.000 & 1.000\\
\bottomrule\end{tabular}\caption{L4 timings for BF16 projection, conversion to FP32 and vLLM-derived sampling, with one group per task. Ratios divide each baseline's total latency by that of \FGS{}. The label $f1$ indicates that multiply-add fusion is enabled.}\label{tab:vllm-head-l4}\end{table*}
\begin{table*}[p]\centering\small\renewcommand{\arraystretch}{0.935}\begin{tabular}{rlrrrr}\toprule
$B$ & Task & \textbf{FGS} $\mu$s & Source $0/f1$ ratio & Direct $6/f1$ ratio & Approx.\ $13/f1$ ratio\\\midrule
1 & 0.5B / LAMBADA & 104.83 & 0.998 & 0.997 & 0.993\\
1 & 0.5B / WikiText & 105.04 & 0.995 & 0.994 & 0.990\\
1 & 1.5B / LAMBADA & 174.16 & 0.999 & 0.999 & 0.995\\
1 & 1.5B / WikiText & 174.23 & 0.997 & 0.997 & 0.995\\
\midrule
8 & 0.5B / LAMBADA & 113.77 & 1.009 & 1.005 & 0.991\\
8 & 0.5B / WikiText & 113.81 & 1.008 & 1.005 & 0.991\\
8 & 1.5B / LAMBADA & 183.22 & 1.006 & 1.005 & 0.996\\
8 & 1.5B / WikiText & 183.51 & 1.004 & 1.003 & 0.994\\
\midrule
16 & 0.5B / LAMBADA & 122.98 & 1.013 & 1.010 & 0.985\\
16 & 0.5B / WikiText & 123.03 & 1.013 & 1.010 & 0.984\\
16 & 1.5B / LAMBADA & 193.01 & 1.008 & 1.005 & 0.990\\
16 & 1.5B / WikiText & 193.44 & 1.008 & 1.005 & 0.989\\
\midrule
32 & 0.5B / LAMBADA & 140.66 & 1.021 & 1.017 & 0.970\\
32 & 0.5B / WikiText & 140.91 & 1.021 & 1.016 & 0.971\\
32 & 1.5B / LAMBADA & 212.42 & 1.013 & 1.011 & 0.980\\
32 & 1.5B / WikiText & 212.46 & 1.013 & 1.010 & 0.980\\
\midrule
64 & 0.5B / LAMBADA & 168.77 & 1.036 & 1.027 & 0.951\\
64 & 0.5B / WikiText & 168.90 & 1.038 & 1.027 & 0.951\\
64 & 1.5B / LAMBADA & 238.95 & 1.028 & 1.021 & 0.966\\
64 & 1.5B / WikiText & 238.65 & 1.026 & 1.018 & 0.966\\
\midrule
128 & 0.5B / LAMBADA & 228.71 & 1.053 & 1.042 & 0.931\\
128 & 0.5B / WikiText & 228.69 & 1.051 & 1.042 & 0.931\\
128 & 1.5B / LAMBADA & 298.35 & 1.041 & 1.031 & 0.947\\
128 & 1.5B / WikiText & 298.47 & 1.041 & 1.032 & 0.946\\
\bottomrule\end{tabular}\caption{H100 timings for BF16 projection, conversion to FP32 and vLLM-derived sampling, with one group per task. Ratios divide each baseline's total latency by that of \FGS{}. The label $f1$ indicates that multiply-add fusion is enabled.}\label{tab:vllm-head-h100}\end{table*}

\clearpage
\subsection{Does filtering save time inside vLLM?}\label{app:native}

Table~\ref{tab:speed} compares scoring rules in a common pair of GPU kernels. Panel B of Table~\ref{tab:native} tests whether the savings persist inside vLLM's own sampling routine. We extracted \texttt{gumbel\_sample} and both kernels from the vLLM revision in Table~\ref{tab:asset-pins}.

The first kernel reads a map from rows to requests, 64-bit seeds and token positions from GPU memory. Each row's request determines its seed. vLLM combines this seed with the position and candidate index to generate a draw. We change only how this kernel selects each tile's winner. The original second kernel compares tile winners and returns a 64-bit token index.

\paragraph{Can fast logarithms alone explain the gain?}
One alternative ranks tokens directly by approximate scores. It approximates a natural logarithm by multiplying the GPU's fast base-two logarithm by $\log 2$. For draws $u<1/4$ it keeps vLLM's polynomial for the inner logarithm. Otherwise it uses the fast approximation on $\max(1-u,2^{-24})$, retaining vLLM's lower limit. Both branches use the approximation for the outer logarithm.

The two-logarithm control uses this approximation only to screen tokens. It adds $2^{-16}$ to the approximate noise before adding the logit. Both FGS filters use the same margin and draws but need only one logarithm for the bound in~\eqref{eq:upper}.

All three filters check up to eight candidates per tile with vLLM's arithmetic. Ties favor smaller indices. If the winner remains uncertain, the filter evaluates the whole tile. Comparing the three filters measures the combined effect of computing a different bound and changing how many tokens still need full scores.

\paragraph{Is the approximation an upper bound?}
On H100 we tested all 276,824,065 FP32 values of $u$ in $[2^{-33},1]$. Without the margin the approximation fell below vLLM's noise at 141,261,111 inputs, by as much as $2^{-18}$. With the margin the smallest gap was $3\cdot 2^{-18}$ above vLLM's noise. Both FGS bounds also stayed at or above the reference. These inputs need not occur equally often, so the count does not estimate an error rate. We checked the logarithm and margin instructions in the GPU's intermediate assembly (PTX). The results apply to the tested arithmetic.

\paragraph{Choosing tile widths.}
We used one H100 80GB with PyTorch 2.5.1, CUDA 12.4 and Triton 3.1.0. The sampler received FP32 logits at temperature one, without bias, draft tokens or cached logits. Timings exclude compilation, Python allocation and serving overhead.

We kept vLLM at its original width of 1,024. For each batch size and variant, we tested widths 1,024, 4,096 and 16,384 on Gaussian logits with standard deviations 1 and 4. For each standard deviation we took the median over five rounds of 40 calls each. We chose the width that minimized the geometric mean of the two medians. The best width was 1,024 for every variant except direct approximation at $B=128$, which favored 4,096. Thus tuning full evaluation left vLLM's original width unchanged.

\paragraph{Pairing the measurements.}
We reused the four logit matrices from Appendix~\ref{app:second} with new random keys. Per task, the 16 groups at $B=1$ use the last state of each document. The eight groups at $B=16$ partition all 128 states. The four groups at $B=128$ each use all states with different keys.

We numbered tasks $t$, groups $j$ and requests $r$ from zero. We used the smaller model first and ran WikiText-2 before LAMBADA for each model. We mapped rows to requests in reverse order and assigned request $r$ the seed $851027+2003t+101j+1000003r$. Positions were the last eight token indices per document. Each group followed the seven-round protocol in Appendix~\ref{app:experiments}.

At $B=128$ the two-logarithm control took $77.65\,\mu$s per batch, slightly longer than vLLM's $77.28\,\mu$s. The tighter FGS filter took $66.27\,\mu$s, with speedups over vLLM from $1.164$ to $1.167\times$ across tasks. At $B=1$ it was faster than the control in 61 of 64 groups but faster than vLLM in only nine (Table~\ref{tab:paired-cmp}).

\begin{table}[H]
\centering\small
\caption{\textbf{How often is the tighter FGS filter faster?} Within each group we divide the baseline's median latency by the filter's median on the same inputs and keys. We report the geometric mean of these ratios and the fraction of groups in which FGS was faster. Ratios above one favor FGS.}
\label{tab:paired-cmp}
\setlength{\tabcolsep}{3.0pt}
\begin{tabular*}{\linewidth}{@{\extracolsep{\fill}}lrrrr@{}}
\toprule
 & \multicolumn{2}{c}{vLLM} & \multicolumn{2}{c}{Two logarithms with margin}\\
\cmidrule(lr){2-3}\cmidrule(l){4-5}
$B$ & Ratio & Groups & Ratio & Groups\\
\midrule
1 & 0.974 & 9/64 & 1.055 & 61/64\\
16 & 1.130 & 32/32 & 1.127 & 32/32\\
128 & 1.166 & 16/16 & 1.172 & 16/16\\
\bottomrule
\end{tabular*}
\end{table}

\paragraph{Does changing row order change the winner?}
All variants matched vLLM on the 2,624 timed rows. We also replayed each matrix with ten sets of request seeds $621007+137x+1000003r$ for $x=0,\ldots,9$. All 5,120 decisions matched. At $x=0$ we reversed the rows, moving each request mapping and position with its row. Each of the 512 rows kept its original winner.

\paragraph{Where do the direct methods fail?}
We repeated the 2,048 constructed near ties from Appendix~\ref{app:second}, first at width 1,024 and then at each method's chosen width for $B=128$. Direct approximation changed 1,233 decisions in each test. The two-logarithm control and both FGS filters matched every decision.

A separate issue arises when $u$ rounds to one. The library function \texttt{log1p} computes $\log(1+x)$ for argument $x$. Passing $-u$ as in Table~\ref{tab:speed} then gives $\log 0$, leading to noise $-\infty$. To reproduce vLLM's lower limit on $1-u$, the variant in Table~\ref{tab:native} passes $-\min(u,1-2^{-24})$. The clamped variant agrees with vLLM in the endpoint test with seed 119548044, position zero and logits $(20,0)$.

Even with this cap, \texttt{log1p} changed 448 of the 2,048 near ties. In a separate test at position zero with seed 25681 and logits $(0,0.913155734539032)$, vLLM chose index 0 and the clamped variant chose index 1. Fixing the endpoint still leaves rounding differences elsewhere.

\setlength{\intextsep}{6pt plus 1pt minus 1pt}
\setlength{\abovedisplayskip}{5pt plus 1pt minus 1pt}
\setlength{\belowdisplayskip}{5pt plus 1pt minus 1pt}
\setlength{\belowdisplayshortskip}{4pt plus 1pt minus 1pt}
\section{Replay and Filtering with FlashInfer}\label{app:transfer}
\subsection{Can FlashInfer replay vLLM's choices?}

A sampler can repeat its own choices yet disagree with another sampler on the same logits and seeds.

\paragraph{Matching seeds.}
We ran vLLM and FlashInfer 0.6.3~\cite{flashinfer2026} on 512 rows for each seed from 20,121,600 through 20,121,609. All vLLM requests shared the seed. The row index gave both request index and token position. FlashInfer used the Philox random number generator at offset zero. FGS kept vLLM's assignment of draws to tokens.

All three methods repeated their own outputs on a second call. Comparing first calls, FGS matched vLLM throughout. FlashInfer differed on 3,494 of 5,120 decisions (Table~\ref{tab:swap}). Equal seeds can assign different draws to a token. The counts cannot isolate arithmetic effects or measure distributional error.

\begin{table}[H]
\centering\small
\caption{\textbf{Token disagreements with vLLM.} Each task pairs 128 rows with ten seeds for 1,280 comparisons per method.}
\label{tab:swap}
\begin{tabular*}{\linewidth}{@{\extracolsep{\fill}}llrr@{}}
\toprule
Model & Text & FlashInfer & FGS\\
\midrule
0.5B & WikiText-2 & 937 & 0\\
0.5B & LAMBADA & 866 & 0\\
1.5B & WikiText-2 & 903 & 0\\
1.5B & LAMBADA & 788 & 0\\
\midrule
\multicolumn{2}{@{}l}{Total over 5,120} & 3,494 & 0\\
\bottomrule
\end{tabular*}
\end{table}

\paragraph{Latency with different draws.}
In the H100 run of Table~\ref{tab:native}B, we timed FlashInfer's \texttt{sampling\_from\_logits} on the same four FP32 matrices. It generates Philox draws and returns 32-bit indices. Task $t$ and group $j$ used seed $851027+2003t+101j$ and offset zero. Geometric mean times at $B=1,16,128$ were 46.08, 46.26 and $54.75\,\mu$s per batch.

\subsection{Can filtering speed up FlashInfer itself?}

FGS must now match FlashInfer. We use contiguous FP32 rows without remapping and vocabulary size $V$ divisible by four. For four tokens starting at index $i$ in row $r$, we preserve FlashInfer's Philox subsequence $rV+i$, starting offset and draw order.

\paragraph{Which noise must the bound cover?}
NVIDIA's cuRAND library draws $x\in(0,1]$. FlashInfer sets $y=\RN(x(1-2^{-23}))$ so the inner logarithm stays negative even at $x=1$. Converting its base-two logarithms gives the following noise in real arithmetic,
\[
 -(\log 2)\log_2(-\log_2 y)
 =-\log(-\log y)+\log(\log 2).
\]
The inner factor $1/\log 2$ causes a shift that preserves exact rankings but can change rounded ties. We keep it and bound the first term using $u=1-y$ in~\eqref{eq:upper}.

\paragraph{Why revise the margin?}
We tested all 276,824,065 FP32 inputs in $[2^{-33},1]$. The final multiplication can round separately or fuse with the logit addition. We checked both the exact product of FP32 operands and its FP32 rounding. With margin $2^{-16}$, the basic bound fell below the noise at 4,909 inputs and the tighter bound at 41,504. Either failure could discard a winner, so we rejected both settings before timing.

To leave room for rounding near $y=1$, we replaced $1-y$ with
\[
 d=\max\{(1-2^{-21})-y,\,2^{-30}\}.
\]
The smaller argument raises the bound while the floor keeps $d$ positive. In one rounding step we multiply the hardware result for $\log_2 d$ by $-\log 2$ and add $\log(\log 2)+2^{-12}$. The tighter bound also subtracts $d/2$. With margin $2^{-12}$, the basic and tighter bounds had minimum gaps of at least $1.16\times10^{-3}$ and $3.08\times10^{-4}$, respectively. This scan covers the tested expressions and compiler settings. It cannot verify every compiled instruction.

\paragraph{Separating parallelism from filtering.}
FlashInfer assigns one GPU thread block per row. Our control scores every token using one block per 4,096-token segment and four tokens per thread. It keeps FlashInfer's comparisons within blocks. A second kernel merges winners, favoring the later segment on ties.

In both filters, each warp of 32 threads scores the token with the highest bound among its 128 tokens. It then scores the remaining candidates in parallel, keeping every token whose bound reaches or exceeds this score. The threshold stays fixed, so the warp may score tokens the sequential search in Theorem~\ref{thm:main-work} would skip.

\paragraph{Timing and replay.}
We fixed all variants and chose the tighter filter as primary before timing. A separate H100 run used seeds $20276100+100t+j$, offset zero and the PyTorch setup, groups and seven rounds of Appendix~\ref{app:native}. We compiled custom kernels with CUDA 12.6 and fast math. Times include draw generation and merging. Table~\ref{tab:flash-transfer} uses this run's FlashInfer baseline.

All variants matched FlashInfer on 2,624 timed rows, 5,120 replay decisions and four tests of 2,048 rows each, including repeats. The tests used width 8,192 and seed 841907. The first placed near ties within groups of four or across warp or segment boundaries. The others tested ties after rounding, masks and Gaussian logits with offset 16, respectively.

\begin{table}[H]
\centering\small
\caption{\textbf{H100 latency.} Geometric means in $\mu$s per batch. The last three rows share a layout. Ratios divide FlashInfer time by each row's time at $B=128$.}
\label{tab:flash-transfer}
\setlength{\tabcolsep}{2pt}
\begin{tabular*}{\linewidth}{@{\extracolsep{\fill}}lrrrr@{}}
\toprule
Implementation & $B{=}1$ & $B{=}16$ & $B{=}128$ & Ratio\\
\midrule
FlashInfer 0.6.3 & 45.86 & 46.04 & 54.55 & 1.000\\
\midrule
Full evaluation & 4.72 & 10.60 & 56.32 & 0.969\\
FGS, basic bound & 5.14 & 12.51 & 70.05 & 0.779\\
FGS, tighter bound & 5.27 & 12.54 & 70.36 & 0.775\\
\bottomrule
\end{tabular*}
\end{table}

At $B=1$, splitting rows into segments alone cut latency from 45.86 to $4.72\,\mu$s. Full evaluation beat both filters in all 112 groups. Its time divided by the tighter filter's was 0.895, 0.845 and 0.800 at $B=1,16,128$. At $B=128$ FlashInfer was fastest.

\end{document}